\documentclass[letterpaper]{article}
\usepackage[ccby]{aaai2027}
\usepackage[hyphens]{url}
\usepackage{graphicx}
\usepackage{natbib}
\usepackage{caption}
\usepackage{amsmath}
\usepackage{amssymb}
\usepackage{array}
\usepackage{booktabs}
\usepackage{multirow}
\title{TNI-Seg: Textual Non-Interference for Robust Medical Vision-Language
	Segmentation (Extended Version)}
\author{
    Fan Zhang\textsuperscript{\rm 1},
    Shaolin Xin\textsuperscript{\rm 1},
    Hua Wang\textsuperscript{\rm 2}\corresponding
}

\affiliations{
    \textsuperscript{\rm 1}School of Computer Science and Technology,
    Shandong Technology and Business University, Yantai 264005, China\\
    \textsuperscript{\rm 2}School of Computer and Artificial Intelligence,
    Ludong University, Yantai 264025, China\\
    zhangfan@sdtbu.edu.cn, 2024420187@sdtbu.edu.cn, hua.wang@ldu.edu.cn
}
\begin{document}
\maketitle

\begin{abstract}
Medical vision-language segmentation uses textual prompts to guide
pixel-level prediction, yet many existing methods encode the entire prompt
as a unified condition, allowing heterogeneous textual attributes to jointly
affect the predicted mask. When the image and annotated target remain fixed,
however, changes to diagnostic, uncertainty, severity, or redundant
descriptions should not necessarily alter the segmentation boundary, while
image-inconsistent text should not override the available visual evidence.
To study this problem, we propose TNI-Seg, a framework for textual
non-interference under prompt interventions. TNI-Seg first predicts an
image-only base mask and then allows independently extracted, rule-based
attribute phrases to modify it only through clause-local gated residuals.
Counterfactual consistency is imposed on rule-defined mask-invariant edits,
while residual-energy suppression is supervised using parser-identified
negations. We evaluate clean-prompt segmentation, controlled mask-invariant
edits, held-out image-inconsistent prompts, and selected out-of-domain
visual shifts across multiple modalities, anatomical sites, and lesion
types. The results show that TNI-Seg maintains competitive clean-prompt
accuracy, preserves the utility of mask-relevant text, and reduces
prediction changes induced by the evaluated mask-invariant and
image-inconsistent prompts.
\end{abstract}

\section{Introduction}

Medical vision-language segmentation incorporates textual prompts into
pixel-level prediction, allowing target categories, anatomical locations,
appearance attributes, and other contextual information to guide
segmentation. Such textual guidance can help specify the intended target and
provide complementary semantic information beyond visual features alone.
However, a prompt may also contain attributes that are not expected to
determine the annotated target or its spatial extent.

Many existing text-guided segmentation methods encode the entire prompt as a
unified semantic condition, providing no explicit mechanism to regulate how
individual textual attributes affect the final mask. This design can be
problematic when a prompt contains heterogeneous information, including
target-related attributes, diagnostic descriptions, uncertainty expressions,
severity terms, redundant modifiers, or statements that are inconsistent with
the image. We focus on the controlled setting in which the image and reference
mask are fixed, so that the influence of textual changes can be evaluated
independently. Under this setting, replacing ``malignant'' with ``benign'' or
``possible'' with ``confirmed'' should not necessarily alter the segmentation
boundary when the visible lesion and annotated target remain unchanged.
Similarly, an incorrect location or contradictory description should not
arbitrarily override the available visual evidence.

\begin{figure}[!t]
	\centering
	\includegraphics[width=\columnwidth]{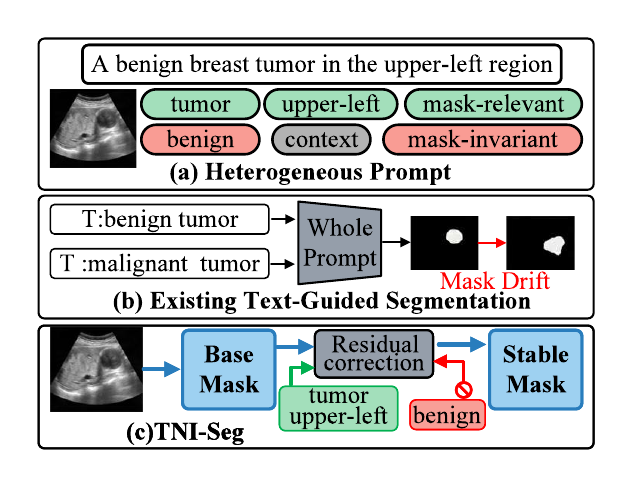}
	\caption{
		Motivation of TNI-Seg. Conventional whole-prompt conditioning allows
		all textual attributes to jointly affect the segmentation mask. Under
		a fixed image--target pair, TNI-Seg preserves corrections from
		mask-relevant clauses while limiting prediction changes induced by
		mask-invariant or image-inconsistent prompt interventions.
	}
	\label{fig:motivation}
\end{figure}

This observation motivates a finer-grained question:
\emph{which textual components should be allowed to modify the segmentation
	mask, and which should remain non-interfering under a fixed target?}
We refer to this principle as \textbf{Textual Non-Interference}. We define it
operationally: for a fixed image--mask pair, editing a clause designated as
mask-invariant by the prompt construction rules should induce only limited
prediction changes, whereas mask-relevant clauses remain available for target
specification and local refinement. Mask-relevant text may describe the target
class, a valid anatomical location, or an attribute related to its spatial
extent. In contrast, diagnostic, uncertainty, severity, or redundant
descriptions are treated as mask-invariant when they do not change the
annotated target. We use image-inconsistent clauses, such as incorrect
locations, organs, classes, or contradictory descriptions, as held-out stress
tests. These operational roles (Appendix~\ref{app:sec:ni_definition}) are defined for controlled evaluation and
should not be interpreted as clinical causal ground truth.

To explicitly control textual influence, we propose TNI-Seg, a medical
vision-language segmentation framework designed for prompt interventions.
TNI-Seg first predicts an image-only base mask from pre-fusion visual features
and then extracts rule-based attribute phrases from the prompt. Each phrase is
encoded independently and can modify the base prediction only through its own
clause-local gated residual over the same visual feature map. Consequently, no
whole-prompt representation directly enters the mask pathway, providing an
explicit and inspectable route through which text can affect the prediction.
During training, counterfactual consistency is imposed on rule-defined
mask-invariant edits, while ungated residual energy is suppressed using
parser-identified negations as weak URE labels. Other
image-inconsistent prompts, including incorrect classes, organs, locations,
contradictions, and hallucinated findings, are reserved for held-out stress
testing.

Our experiments examine whether this constrained textual pathway preserves
standard segmentation performance while reducing undesirable prompt-induced
changes. We evaluate clean-prompt segmentation on six in-domain benchmarks,
controlled prompt interventions on four in-domain benchmarks, and compound
visual--textual shifts across ten selected out-of-domain target datasets.
The evaluation separately considers the utility of mask-relevant clauses,
prediction consistency under mask-invariant edits, responses to held-out
image-inconsistent prompts, and robustness across the selected
source--target pairs. Component ablations and clause-score analyses further
examine how the image-only anchor, rule-based phrase extraction, relevance
scoring, gated residual correction, and non-interference objectives contribute
to these behaviors.

Our contributions are summarized as follows:
\begin{itemize}
	\item We formulate \textbf{Textual Non-Interference} for medical
	vision-language segmentation as prediction stability under rule-defined
	mask-invariant prompt edits while the image--mask pair remains fixed.
	
	\item We propose \textbf{TNI-Seg}, an image-anchored framework in which
	independently extracted attribute phrases can affect the segmentation mask
	only through clause-local gated residual corrections.
	
	\item We establish a controlled evaluation protocol covering clean-prompt
	utility, mask-invariant textual edits, held-out image-inconsistent prompt
	stress tests, and selected out-of-domain visual shifts, together with
	component and clause-score analyses.
\end{itemize}

\begin{figure*}[htbp]
	\centering
	\includegraphics[width=\textwidth]{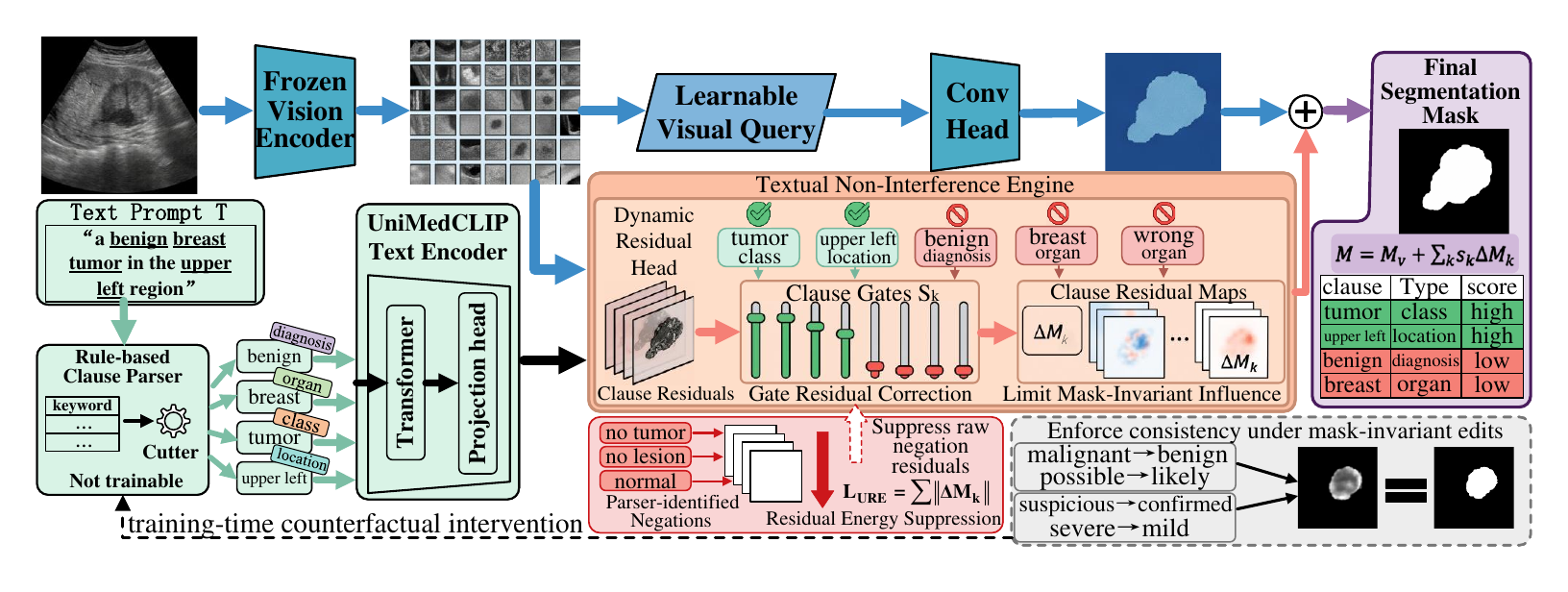}
	\caption{TNI-Seg adds gated phrase residuals $s_k\Delta M_k$ to image-only
		logits $M_v$. Rule-extracted phrases are encoded independently, and each
		gate $s_k$ is image-conditioned. The combined logits $M$ yield the shown
		mask after sigmoid, probability averaging, and thresholding. Training
		encourages consistency under mask-invariant edits and suppresses raw
		residuals for parser-identified negations.}
	\label{fig:main}
\end{figure*}

\section{Related Work}

\noindent\textbf{Medical segmentation and promptable models.}
Medical image segmentation has progressed from task-specific encoder--decoder
networks toward generalist promptable models. Classical architectures such as
U-Net~\cite{ronneberger2015u}, Attention U-Net~\cite{oktay2018attention}, and
nnU-Net~\cite{isensee2021nnu} establish segmentation pipelines, while
Transformer-based methods improve long-range dependency modeling
\cite{liang2023maxformer}. Prior work has also addressed breast lesion
segmentation in ultrasound~\cite{zhao2022focal} and semi-supervised organ
segmentation~\cite{zhao2024guidednet,meng2022uncertainty,zhao2025dvcl}.
Recent SAM-style medical models extend visual promptability through domain
adaptation, lightweight adapters, temporal modeling, or expert routing,
including MedSAM~\cite{ma2024segment}, MedSAM2~\cite{ma2025medsam2},
SAMed-2~\cite{yan2025samed}, MoE-SAM~\cite{li2025moe}, and
Medical SAM3~\cite{jiang2026medical}.
These methods primarily improve visual prompting or concept-level interaction,
rather than regulating how individual textual attributes modify the
segmentation mask.

\noindent\textbf{Medical vision-language segmentation and prompt robustness.}
Medical vision-language segmentation introduces medical terminology or
descriptive text into dense prediction. Representative methods such as
LViT~\cite{li2023lvit} and TGCAM~\cite{guo2024common} use textual supervision
or terminology-aware guidance, while more recent approaches combine language
with promptable segmentation or multimodal reasoning, including
TGSAM-2~\cite{yuan2025tgsam}, PRS-Med~\cite{trinh2026prs},
MedVL-SAM2~\cite{xing2026medvl}, and
MedCLIPSeg~\cite{koleilat2026medclipseg}.
LLMs have also been used to guide attention in few-shot
segmentation~\cite{xiao2026focus}.
Related work spans continual vision--language
learning~\cite{xiao2026reversible,xu_2026_CVPR,zhang2026interference},
sparse-view reconstruction~\cite{xiao2026path}, and monocular 3D scene
completion~\cite{yao2025depthssc}.
Prompt robustness has also been examined under incomplete, ambiguous,
or perturbed descriptions, as in ARSeg~\cite{wang2025towards}.
However, existing methods commonly fuse the prompt as a unified representation
or assess robustness only at the overall prediction level, without explicitly
controlling the contribution of individual attributes. TNI-Seg instead
extracts rule-based attribute phrases, estimates their mask relevance, and
restricts each phrase to a clause-local gated residual over an image-only
prediction.

\section{Method}

\subsection{Overview}

Given a medical image $I$ and prompt $T$, TNI-Seg predicts a binary mask
$\hat{Y}$ while limiting textual attributes not expected to modify the
annotated target or its spatial extent. Instead of encoding $T$ as a unified
condition, TNI-Seg extracts rule-based attribute phrases and regulates them
independently; a phrase is treated as mask-relevant when the prompt construction
rules designate it as specifying the target identity or spatial extent. These
roles support controlled learning and evaluation rather than clinical causal
annotation. The model uses frozen UniMedCLIP~\cite{khattak2024unimed} image and text encoders with a
trainable visual adapter. The image stream is computed without prompt fusion,
and each phrase can modify the image-only prediction only through its own gated
residual. The TNI-specific heads add 2.11M parameters, yielding 4.22M trainable
parameters and 202.56 GFLOPs per sampled $224\times224$ forward pass.
Appendix Tables~\ref{app:tab:complexity} and~\ref{app:tab:efficiency_comparison}
detail parameter counts and multi-sample FLOPs, respectively.

\subsection{Clause-aware Gated Residual Segmentation}

\noindent\textbf{Rule-based attribute phrase extraction.}
We operationalize each clause as a lexicon-matched attribute phrase:
\begin{equation}
	T \rightarrow \mathcal{C}=\{c_k\}_{k=1}^{K}.
\end{equation}
The deterministic parser (Appendix~\ref{app:sec:clause_parser}) returns at most $K=8$ phrases from the types
class, location, number, shape, size, diagnosis, severity, appearance,
organ, negation, and other, with uncertainty terms assigned to the
diagnosis type. Unused slots are filled with \texttt{[PAD]} and assigned $m_k=0$.
They contribute neither to the prediction nor to the phrase-level
auxiliary losses. Each
valid phrase is encoded independently using a frozen text encoder and a
learned type embedding to obtain a normalized feature $q_k$.

\noindent\textbf{Image-only anchor and clause-local residuals.}
Let $E_v$ and $E_t$ denote the frozen encoders, $A_v$ the visual adapter,
$r_k$ the type embedding, $\phi$ global average pooling, and $m_k$ the
valid-phrase indicator. The prediction pathway is
\begin{equation}
	\begin{aligned}
		F_v&=A_v(E_v(I)), & z_v&=\operatorname{Norm}(\phi(F_v)),\\
		q_k&=\operatorname{Norm}(E_t(c_k)+r_k), & v&=h_v(v_0),\\
		M_v&=\langle v,F_v\rangle, & d_k&=h_r(q_k),\\
		\Delta M_k&=\langle d_k,F_v\rangle,
		& \rho_k&=\langle W_vz_v,W_qq_k\rangle,\\
		s_k&=\sigma\!\left(g_\theta([z_v,q_k,\rho_k])\right)m_k,\\
		M&=M_v+\sum_{k=1}^{K}s_k\Delta M_k,
		& \hat{Y}&=\sigma(M),
	\end{aligned}
\end{equation}
where $v_0$ is a learned visual query and $W_v,W_q$ are learned
projections. Here, $s_k$ is both a learned clause relevance score and the
gate controlling the corresponding residual magnitude. Appendix
Table~\ref{app:tab:architecture} gives the layer dimensions of $h_v$, $h_r$,
and $g_\theta$. Because $F_v$ is
computed before any text interaction, $M_v$ depends only on the image,
whereas $\Delta M_k$ and $s_k$ depend on $F_v$ and the individual $q_k$.
No whole-prompt representation enters the mask pathway; text can modify the
prediction only through the explicit term $s_k\Delta M_k$.

\subsection{Textual Non-Interference Learning}

\noindent\textbf{Counterfactual non-interference.}
We apply textual non-interference to edits that leave the image, the target
identity, and the annotated spatial extent unchanged. A valid instruction
to switch from target $A$ to target $B$ is outside this constraint and is
evaluated against the annotation for $B$. We construct $T^{\mathrm{cf}}$
using the replacements in Appendix Table~\ref{app:tab:counterfactual},
such as replacing \emph{malignant} with \emph{benign}, and enforce consistency between the paired predictions:
\begin{equation}
	\mathcal{L}_{\mathrm{NI}}
	=
	\frac{1}{HW}
	\left\|
	\hat{Y}(I,T)-\hat{Y}(I,T^{\mathrm{cf}})
	\right\|_1.
\end{equation}
This objective penalizes prediction changes caused by controlled
mask-invariant edits. The term counterfactual refers here to a paired textual
intervention rather than an identified causal intervention in the clinical
data-generating process.

\noindent\textbf{Residual energy suppression.}
During training, the parser uses negation phrases as weak URE labels.
Let $u_k$ indicate whether phrase $c_k$ is a parser-identified negation. We
suppress its ungated residual energy using
\begin{equation}
	\mathcal{L}_{\mathrm{URE}}
	=
	\frac{\sum_{k=1}^{K}u_km_k\|\Delta M_k\|_1}
	{HW\max\!\left(1,\sum_{k=1}^{K}u_km_k\right)}.
\end{equation}
Incorrect-class, incorrect-organ, incorrect-location, contradictory, and
hallucinated prompts are reserved for held-out stress testing and are not
directly supervised by $\mathcal{L}_{\mathrm{URE}}$.

\newcommand{\cleanPromptTable}{%
	\begin{table}[!t]
		\centering
		
		\small
		\setlength{\tabcolsep}{0.7mm}
			\begin{tabular}{@{}lcccc@{}}
			\toprule
			\textbf{Method} & \textbf{10\%} & \textbf{25\%} & \textbf{50\%} & \textbf{100\%} \\
			\midrule
			U-Net & 60.95/64.43 & 62.74/66.16 & 71.61/75.14 & 78.49/82.07 \\
			U-Net++ & 63.72/67.08 & 65.86/69.21 & 73.15/76.31 & 78.44/81.79 \\
			DeepLabv3 & 61.32/64.84 & 65.39/69.10 & 68.58/72.57 & 73.28/77.42 \\
			AttnUNet & 62.78/66.25 & 64.97/68.53 & 71.34/74.96 & 76.30/79.77 \\
			nnUNet & 73.45/77.37 & 76.73/80.66 & 78.86/82.68 & 81.40/85.08 \\
			Swin-UNet & 53.04/57.91 & 54.69/59.24 & 55.89/61.25 & 65.03/69.32 \\
			TransUNet & 52.69/56.38 & 55.25/58.95 & 55.22/59.30 & 67.22/71.15 \\
			\midrule
			LViT & 66.51/68.80 & 75.66/78.12 & 78.88/81.34 & 83.35/85.89 \\
			\shortstack[l]{Ariadne's\\Thread} & 61.34/62.75 & 63.09/64.51 & 65.65/66.92 & 70.07/71.49 \\
			EoMT-CLIP & 74.07/77.41 & 76.29/79.84 & 79.19/82.78 & 82.93/86.35 \\
			CLIPSeg & 74.66/77.75 & 78.31/81.34 & 79.63/82.58 & 84.87/87.74 \\
			DenseCLIP & 67.84/70.33 & 70.23/72.70 & 72.09/74.45 & 74.19/76.89 \\
			ZegCLIP & 61.25/63.72 & 72.46/75.01 & 76.21/78.80 & 78.98/81.69 \\
			SAN & 74.13/76.97 & 76.13/78.91 & 78.80/81.52 & 81.62/84.35 \\
			\shortstack[l]{MaPLe +\\Decoder} & 74.81/77.90 & 79.64/82.60 & 82.81/85.80 & 84.94/87.91 \\
			\shortstack[l]{VLSM-\\Adapter} & 74.47/77.50 & 77.63/80.53 & 80.83/83.77 & 83.85/86.72 \\
			\shortstack[l]{Causal\\CLIPSeg} & 71.19/73.74 & 75.42/78.00 & 78.60/81.22 & 81.34/84.20 \\
			CAT-Seg & 78.76/81.50 & 81.12/83.92 & 83.32/85.61 & 85.90/88.31 \\
			MedCLIPSeg & \underline{81.10}/\underline{83.94} & \underline{85.08}/\underline{87.85} & \underline{87.18}/\underline{89.95} & \underline{88.66}/\underline{91.35} \\
			\midrule
			\textbf{TNI-Seg} & \textbf{82.04}/\textbf{84.87} & \textbf{86.22}/\textbf{88.99} & \textbf{88.27}/\textbf{91.02} & \textbf{89.54}/\textbf{92.23} \\
			\bottomrule
		\end{tabular}
		\caption{
			Six-dataset macro DSC/NSD (\%) at four training-data ratios.
			Each cell lists DSC followed by NSD. Appendix~\ref{app:sec:baseline_sources}
			identifies the baseline sources. Appendix Tables~\ref{app:tab:clean_10}--\ref{app:tab:clean_100}
			give the available per-dataset scores.
			Bold/underlined: best/second-best.
		}
		\label{tab:main_comparison_single}
	\end{table}
}

\subsection{Overall Training and Inference}

The final prediction is optimized using equally weighted Dice and binary
cross-entropy losses. A sparsity term discourages uniformly high clause
scores:
\begin{equation}
	\begin{aligned}
		\mathcal{L}_{\mathrm{seg}}
		&=
		0.5\,\mathcal{L}_{\mathrm{Dice}}
		+
		0.5\,\mathcal{L}_{\mathrm{BCE}},\\
		\mathcal{L}_{\mathrm{sp}}
		&=
		\frac{\sum_{k=1}^{K}m_ks_k}
		{\max\!\left(1,\sum_{k=1}^{K}m_k\right)}.
	\end{aligned}
\end{equation}
The image-only output is supervised by the same segmentation objective,
denoted by $\mathcal{L}_{\mathrm{base}}$. Rule-guided weak labels $a_k$ are
further used to stabilize clause relevance learning:
\begin{equation}
	\mathcal{L}_{\mathrm{clause}}
	=
	\frac{\sum_{k=1}^{K}m_k
		\operatorname{BCE}(s_k,a_k)}
	{\max\!\left(1,\sum_{k=1}^{K}m_k\right)}.
\end{equation}
Here, $a_k$ indicates whether a phrase is expected to affect the target under
the predefined prompt construction rules and is not treated as independent
causal ground truth. Appendix Table~\ref{app:tab:lexicon} lists the
weak relevance and negation labels by phrase type.

With the loss weights given in Appendix~\ref{app:sec:training_objectives},
the complete objective is
\begin{equation}
	\begin{aligned}
		\mathcal{L}
		=&\
		\mathcal{L}_{\mathrm{seg}}
		+\lambda_{\mathrm{soft}}\mathcal{L}_{\mathrm{soft}}
		+\lambda_b\mathcal{L}_{\mathrm{base}}
		+\lambda_{\mathrm{ni}}\mathcal{L}_{\mathrm{NI}}\\
		&+\lambda_u\mathcal{L}_{\mathrm{URE}}
		+\lambda_s\mathcal{L}_{\mathrm{sp}}
		+\lambda_c\mathcal{L}_{\mathrm{clause}},
	\end{aligned}
\end{equation}
where $\mathcal{L}_{\mathrm{soft}}$ is the backbone-specific objective retained
unchanged. Its formulation, all loss weights, and architectural details of
$h_v$, $h_r$, and $g_\theta$ are provided in the supplement.

For TNI-Seg and MedCLIPSeg, we apply sigmoid to the logits from each of
30 forward passes and average the resulting probability maps. Pixels
with mean probability greater than $0.5$ are labeled foreground.
Deterministic baselines use their native single-pass inference.
For mechanism analysis, we retain the image-only map, gated residual responses,
and clause scores from the first pass (Appendix~\ref{app:sec:train_inference}).

\section{Experiments}

\subsection{Experimental Settings}
\label{sec:experimental_settings}

\noindent\textbf{Protocol and implementation.}
Clean-prompt performance is evaluated on six in-domain benchmarks using
$10\%$, $25\%$, $50\%$, and $100\%$ training data. Paired interventions
are tested on BUSI, BTMRI, ISIC, and Kvasir, with 1,562 images per
intervention, while OOD evaluation uses ten selected targets from four
source checkpoints without adaptation. TNI-Seg uses last-epoch
checkpoints. We follow MedCLIPSeg~\cite{koleilat2026medclipseg} for
data splits, preprocessing,
augmentation, optimization, and scheduling. CLIP-based baselines share the
UniMedCLIP ViT-B/16 image encoder and PubMedBERT text encoder. All paired
comparisons retain the same image--mask pair. Experiments use one 40\,GB
NVIDIA A100, PyTorch 2.9.0, and Transformers 4.56.0. Appendix
Tables~\ref{app:tab:id_data} and~\ref{app:tab:ood_pairs} list the dataset
splits and OOD pairs, respectively. Appendix~\ref{app:sec:optimization}
details preprocessing and training.

\noindent\textbf{Compared methods.}
We compare with unimodal U-Net~\cite{ronneberger2015u},
U-Net++~\cite{zhou2019unet++},
DeepLabv3~\cite{yurtkulu2019semantic},
AttnUNet~\cite{oktay2018attention},
nnUNet~\cite{isensee2021nnu},
Swin-UNet~\cite{cao2021swin}, and
TransUNet~\cite{chen2024transunet};
generic text-driven LViT~\cite{li2023lvit} and
Ariadne's Thread~\cite{zhong2023ariadne}; and CLIP-based
EoMT-CLIP~\cite{kerssies2025your},
CLIPSeg~\cite{luddecke2022image},
DenseCLIP~\cite{rao2022denseclip},
ZegCLIP~\cite{zhou2023zegclip},
SAN~\cite{xu2023side},
MaPLe~\cite{khattak2023maple},
MaPLe + Decoder~\cite{khattak2023maple},
VLSM-Adapter~\cite{dhakal2024vlsm},
CausalCLIPSeg~\cite{chen2024causalclipseg},
CAT-Seg~\cite{cho2024cat}, and
MedCLIPSeg~\cite{koleilat2026medclipseg}.

\noindent\textbf{Prompt construction.}
Prompts are generated from deterministic dataset-specific templates without
an LLM. Training counterfactuals replace the first matched diagnosis,
uncertainty, severity, or non-boundary appearance phrase; otherwise, a fixed
suspicious-appearance phrase is appended. Parser-identified negations provide
weak URE labels for $\mathcal{L}_{\mathrm{URE}}$. Evaluation
separately tests diagnosis, uncertainty, severity, and redundancy edits
(Appendix Table~\ref{app:tab:interventions}).
Incorrect locations, classes, organs, contradictions, and hallucinated
findings are held-out image-inconsistent stress tests, while full-template
variants modify multiple attributes. All prompt pairs are automatically
validated against predefined rules.

\noindent\textbf{Metrics.}
We report DSC and normalized surface Dice (NSD) after resizing predictions
to the native ground-truth grid by nearest-neighbor interpolation.
NSD uses a two-pixel tolerance with unit pixel spacing. Let $P_c$ and $P_i$ denote
the probability maps for clean and intervened prompts, with
$M_c=\mathbf{1}[P_c>0.5]$ and $M_i=\mathbf{1}[P_i>0.5]$. Prompt-induced
changes are measured by
\begin{equation}
	\begin{aligned}
		\Delta\mathrm{DSC}
		&=\mathrm{DSC}(M_c,Y)-\mathrm{DSC}(M_i,Y),\\
		\mathrm{Abs}\Delta\mathrm{DSC}
		&=\left|\mathrm{DSC}(M_c,Y)-\mathrm{DSC}(M_i,Y)\right|,\\
		\mathrm{MIE}
		&=\lVert P_c-P_i\rVert_1/(HW),\\
		\mathrm{P\mbox{-}Dice}
		&=\frac{2|M_c\cap M_i|+\epsilon}
		{|M_c|+|M_i|+\epsilon},\\
		\mathrm{FPA}
		&=|M_i\cap(1-Y)|/(HW),\\
		\mathrm{URE\mbox{-}P}
		&=\lVert M_i-M_c\rVert_1/(HW).
	\end{aligned}
\end{equation}
Signed $\Delta\mathrm{DSC}$ indicates the direction of accuracy change,
whereas $\mathrm{Abs}\Delta\mathrm{DSC}$ measures its magnitude. MIE and
P-Dice quantify probability and mask consistency, respectively; FPA measures
foreground outside the annotation. URE-P is an output-level intervention
proxy distinct from $\mathcal{L}_{\mathrm{URE}}$.

OOD accuracy and stability are summarized by
\begin{equation}
	\mathrm{RobustHM}
	=
	\frac{2D_{\mathrm{ood}}(1-\mathrm{MIE})}
	{D_{\mathrm{ood}}+(1-\mathrm{MIE})},
\end{equation}
where $D_{\mathrm{ood}}$ denotes clean-prompt OOD DSC.
For each of the 40 OOD cells (10 source--target pairs and four
interventions), we compute RobustHM from the cell's mean clean-prompt
DSC and mean MIE. We then average the 40 cell-level scores with equal
weight. Appendix~\ref{app:sec:metric_details} details metric aggregation
and the handling of empty masks. Lower $\mathrm{Abs}\Delta\mathrm{DSC}$, MIE, FPA, and URE-P
and higher P-Dice and RobustHM indicate improved stability.

\newcommand{\textUtilityTable}{%
	\begin{table}[!t]
		\centering
		
		\small
		\setlength{\tabcolsep}{1mm}
			\begin{tabular}{@{}lccccc@{}}
				\toprule
				
				\multirow{2}{*}{\textbf{Condition}}
				& \multicolumn{2}{c}{\textbf{10\%}}
				& \multicolumn{2}{c}{\textbf{100\%}}
				& \multirow{2}{*}{
					$\Delta_{\mathrm{Text}}^{\mathrm{DSC}}$
					(pp)$\uparrow$
				} \\
				\cmidrule(lr){2-3}
				\cmidrule(lr){4-5}
				& DSC$\uparrow$
				& NSD$\uparrow$
				& DSC$\uparrow$
				& NSD$\uparrow$
				& \\
				
				\midrule
				
				Image-only base
				& 79.62 & 82.05
				& 88.31 & 90.94
				& -- \\
				
				Mask-invariant only
				& 79.73 & 82.12
				& 88.35 & 90.98
				& +0.08 \\
				
				Mask-relevant only
				& 81.88 & 84.72
				& 89.43 & 92.10
				& +1.69 \\
				
				Full clean prompt
				& \textbf{82.04} & \textbf{84.87}
				& \textbf{89.54} & \textbf{92.23}
				& \textbf{+1.83} \\
				
				\bottomrule
			\end{tabular}
		
		\caption{
			Selective text utility (DSC/NSD in \%) macro-averaged across datasets
			using the same checkpoints. All conditions retain the image-only base
			and differ only in the clause residuals enabled at inference.
			$\Delta_{\mathrm{Text}}^{\mathrm{DSC}}$ denotes the average DSC gain
			over the image-only condition.
		}
		\label{tab:text_utility}
		
	\end{table}
}

\newcommand{\maskInvariantTable}{%
	\begin{table*}[!t]
		\centering
		
		\small
		\setlength{\tabcolsep}{2.8pt}
		\begin{tabular}{lccccccc}
			\toprule
			\multirow{2}{*}{\textbf{Method}}
			& \multicolumn{5}{c}{\textbf{Signed $\Delta$DSC} $(\rightarrow 0)$}
			& \textbf{MIE} $\downarrow$
			& \textbf{P-Dice} $\uparrow$ \\
			\cmidrule(lr){2-6}
			& Diag.
			& Uncert.
			& Sev.
			& Redun.
			& Avg.
			& & \\
			\midrule
			
			LViT
			& 0.0518 & 0.0406 & 0.0462 & 0.0584 & 0.0493 & 0.0307 & 0.9089 \\
			CLIPSeg
			& 0.0564 & 0.0431 & 0.0497 & 0.0648 & 0.0535 & 0.0342 & 0.8993 \\
			MaPLe + Decoder
			& 0.0412 & 0.0317 & 0.0368 & 0.0509 & 0.0402 & 0.0246 & 0.9258 \\
			VLSM-Adapter
			& 0.0359 & 0.0278 & 0.0321 & 0.0447 & 0.0351 & 0.0209 & 0.9374 \\
			CausalCLIPSeg
			& 0.0308 & 0.0246 & 0.0272 & 0.0385 & 0.0303 & 0.0171 & 0.9479 \\
			CAT-Seg
			& 0.0374 & 0.0285 & 0.0336 & 0.0461 & 0.0364 & 0.0218 & 0.9342 \\
			MedCLIPSeg
			& 0.0247 & 0.0186 & 0.0213 & 0.0319 & 0.0241 & 0.0139 & 0.9586 \\
			\midrule
			\textbf{TNI-Seg}
			& \textbf{0.0028}
			& \textbf{-0.0001}
			& \textbf{0.0000}
			& \textbf{0.0071}
			& \textbf{0.0025}
			& \textbf{0.0018}
			& \textbf{0.9895} \\
			\bottomrule
		\end{tabular}
		\caption{
			Prediction stability under mask-invariant diagnosis (Diag.),
			uncertainty (Uncert.), severity (Sev.), and redundancy (Redun.)
			edits. Signed $\Delta$DSC values closer to zero indicate smaller
			net accuracy changes; lower MIE and higher P-Dice indicate greater
			prediction consistency.
		}
		\label{tab:mask_invariant_intervention}
	\end{table*}
}

\newcommand{\imageInconsistentTable}{%
	\begin{table*}[!t]
		\centering
		
		\small
		\setlength{\tabcolsep}{4.0pt}
		\begin{tabular}{lccccc}
			\toprule
			\multirow{2}{*}{\textbf{Method}}
			& \multicolumn{4}{c}{
				\textbf{Image-Inconsistent Prompt Effect} $\downarrow$
			}
			& \textbf{URE-P} $\downarrow$ \\
			\cmidrule(lr){2-5}
			\cmidrule(lr){6-6}
			& Loc. Shift
			& Wrong Class $\mathrm{Abs}\Delta$DSC
			& Wrong Organ FPA
			& Contrad. $\mathrm{Abs}\Delta$DSC
			& \\
			\midrule
			
			LViT
			& 0.0421 & 0.2654 & 0.0497 & 0.3201 & 0.0726 \\
			
			CLIPSeg
			& 0.0712 & 0.2554 & 0.0743 & 0.3279 & 0.0526 \\
			
			CAT-Seg
			& 0.0422 & 0.2650 & 0.0869 & 0.2623 & 0.1013 \\
			
			MaPLe + Decoder
			& 0.0729 & 0.3038 & 0.0543 & 0.3312 & 0.0876 \\
			
			VLSM-Adapter
			& 0.0797 & 0.2262 & 0.0506 & 0.3784 & 0.0920 \\
			
			CausalCLIPSeg
			& 0.0568 & 0.2368 & 0.0755 & 0.3725 & 0.0593 \\
			
			MedCLIPSeg
			& 0.0721 & 0.2425 & 0.0790 & 0.2759 & 0.1029 \\
			\midrule
			
			\textbf{TNI-Seg}
			& \textbf{0.0166}
			& \textbf{0.1588}
			& \textbf{0.0186}
			& \textbf{0.1850}
			& \textbf{0.0222} \\
			
			\bottomrule
		\end{tabular}
		\caption{
			Responses to held-out image-inconsistent prompts involving incorrect
			locations, classes, organs, and contradictory descriptions. Lower
			values indicate smaller prompt-induced prediction changes. These
			interventions are used only for stress testing and are not directly
			supervised by $\mathcal{L}_{\mathrm{URE}}$.
		}
		\label{tab:unsupported_text}
	\end{table*}
}

\newcommand{\oodInterventionTable}{%
	\begin{table*}[!t]
		\centering
		
		\small
		\setlength{\tabcolsep}{3.2pt}
		\begin{tabular}{lccccccc}
			\toprule
			\multirow{2}{*}{\textbf{Method}}
			& \textbf{Clean}
			& \multicolumn{4}{c}{\textbf{Intervention Effect}}
			& \textbf{Agreement}
			& \textbf{Overall} \\
			\cmidrule(lr){2-2}
			\cmidrule(lr){3-6}
			\cmidrule(lr){7-7}
			\cmidrule(lr){8-8}
			& OOD DSC$\uparrow$
			& Signed $\Delta$DSC$(\rightarrow 0)$
			& Abs. $\Delta$DSC$\downarrow$
			& MIE$\downarrow$
			& FPA$\downarrow$
			& P-Dice$\uparrow$
			& RobustHM$\uparrow$ \\
			\midrule
			
			LViT
			& 0.6499 & 0.1193 & 0.1486 & 0.0427
			& 0.0628 & 0.6941 & 0.7685 \\
			
			CLIPSeg
			& 0.6922 & 0.1376 & 0.1632 & 0.0524
			& 0.0693 & 0.6618 & 0.7953 \\
			
			CAT-Seg
			& 0.7457 & 0.1018 & 0.1369 & 0.0361
			& 0.0497 & 0.7462 & 0.8376 \\
			
			MaPLe + Decoder
			& 0.6685 & 0.1132 & 0.1391 & 0.0408
			& 0.0476 & 0.7265 & 0.7805 \\
			
			VLSM-Adapter
			& 0.7328 & 0.0927 & 0.1194 & 0.0319
			& 0.0521 & 0.7743 & 0.8309 \\
			
			CausalCLIPSeg
			& 0.5386 & 0.0854 & 0.1158 & 0.0336
			& 0.0307 & 0.7826 & 0.6802 \\
			
			MedCLIPSeg
			& 0.7902 & 0.0643 & 0.0916 & 0.0243
			& 0.0268 & 0.8264 & 0.8694 \\
			\midrule
			
			\textbf{TNI-Seg}
			& \textbf{0.8013}
			& \textbf{0.0487}
			& \textbf{0.0762}
			& \textbf{0.0168}
			& \textbf{0.0211}
			& \textbf{0.8537}
			& \textbf{0.8807} \\
			
			\bottomrule
		\end{tabular}
		\caption{
			Prompt interventions on selected OOD pairs. Signed $\Delta$DSC near
			zero and low absolute $\Delta$DSC and MIE indicate small effects.
			Lower FPA means less false-positive foreground. Higher OOD DSC,
			P-Dice, and RobustHM are better.
		}
		\label{tab:ood_text_intervention}
	\end{table*}
}

\newcommand{\qualitativeFigure}{%
	\begin{figure*}[!t]
		\centering
		\includegraphics[
		width=\textwidth,
		keepaspectratio
		]{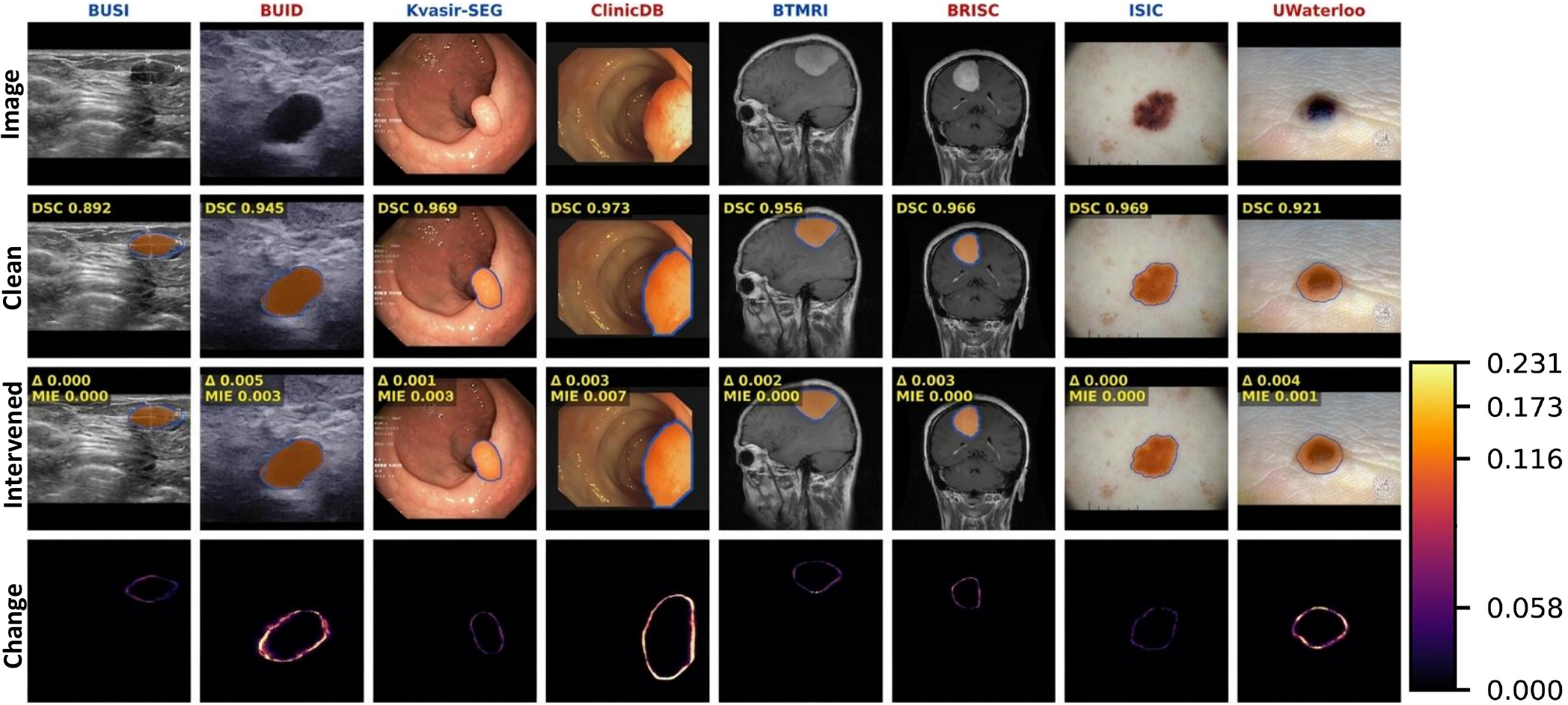}
		\caption{
			Qualitative results under clean and intervened prompts on ID and OOD datasets. Rows show images, clean and intervened predictions, and absolute probability-difference maps; ID and OOD cases are marked in blue and red.
		}
		\label{fig:text_intervention_qualitative}
	\end{figure*}
}

\newcommand{\ablationTable}{%
	\begin{table*}[!t]
		\centering
		
		\small
		\setlength{\tabcolsep}{3.6pt}
		\begin{tabular}{lccccc}
			\toprule
			\multirow{2}{*}{\textbf{Variant}}
			& \textbf{Clean}
			& \multicolumn{3}{c}{\textbf{Prompt Intervention}}
			& \textbf{OOD} \\
			\cmidrule(lr){2-2}
			\cmidrule(lr){3-5}
			\cmidrule(lr){6-6}
			& DSC$\uparrow$
			& MI MIE$\downarrow$
			& URE-P$\downarrow$
			& Wrong-loc. Shift$\downarrow$
			& Signed $\Delta$DSC$(\rightarrow 0)$ \\
			\midrule
			
			w/o image-only base
			& 0.8427
			& 0.0306
			& 0.1048
			& 0.0924
			& 0.1463 \\
			
			w/o clause extraction
			& 0.8619
			& 0.0368
			& 0.0887
			& 0.0746
			& 0.1285 \\
			
			w/o relevance scoring
			& 0.8546
			& 0.0489
			& 0.1235
			& 0.1018
			& 0.1539 \\
			
			w/o residual-only correction
			& 0.8674
			& 0.0407
			& 0.1376
			& 0.1293
			& 0.1678 \\
			
			w/o $\mathcal{L}_{\mathrm{NI}}$
			& 0.8838
			& 0.0624
			& 0.0659
			& 0.0567
			& 0.1256 \\
			
			w/o $\mathcal{L}_{\mathrm{URE}}$
			& 0.8829
			& 0.0167
			& 0.1726
			& 0.0935
			& 0.1408 \\
			
			w/o sparsity/selectivity
			& 0.8887
			& 0.0141
			& 0.0608
			& 0.0419
			& 0.0937 \\
			
			\midrule
			\textbf{Full TNI-Seg}
			& \textbf{0.8954}
			& \textbf{0.0018}
			& \textbf{0.0222}
			& \textbf{0.0166}
			& \textbf{0.0487} \\
			\bottomrule
		\end{tabular}
		\caption{
			Component ablation macro-averaged over the datasets and intervention
			protocols used in this study. MI denotes mask-invariant edits, and
			URE-P is the output-level intervention-response proxy. Signed OOD
			$\Delta$DSC values closer to zero indicate smaller net accuracy changes.
		}
		\label{tab:ablation}
	\end{table*}
}

\newcommand{\clauseAnalysisFigure}{%
	\begin{figure*}[!t]
		\centering
		\includegraphics[width=\textwidth,keepaspectratio]
		{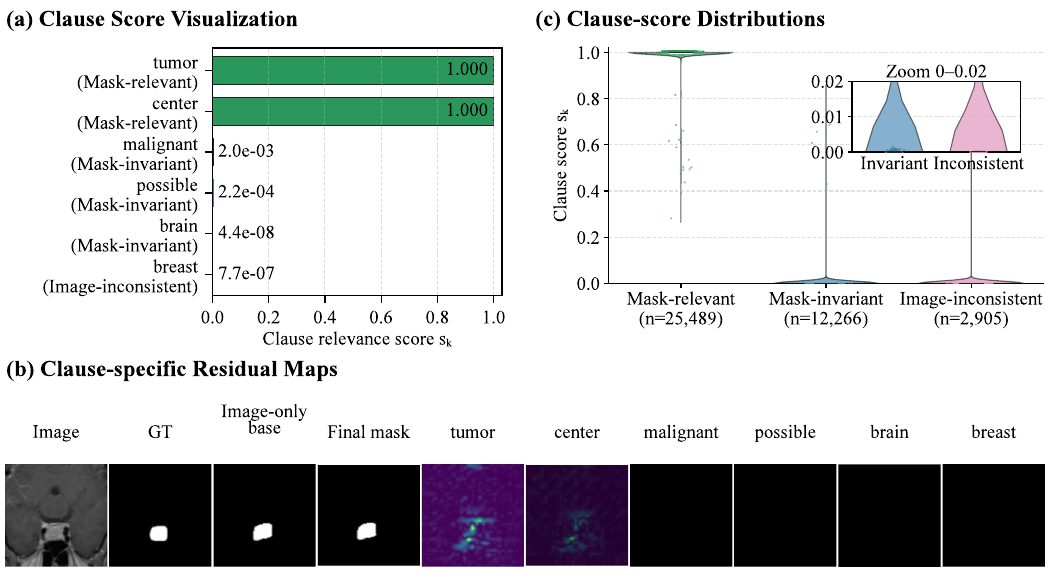}
		\caption{
			Agreement between learned clause scores and rule-defined phrase roles.
			(a) Scores of representative phrases in a BTMRI case.
			(b) Image-only and final predictions with clause-local residuals;
			mask-relevant phrases produce localized corrections, whereas
			mask-invariant and image-inconsistent phrases have limited responses.
			(c) Clause-score distributions across the evaluated test sets.
		}
		\label{fig:clause_analysis}
	\end{figure*}
}

\cleanPromptTable
\subsection{Clean-Prompt Segmentation Performance}

We first examine whether constraining textual influence reduces segmentation
accuracy under clean and visually consistent prompts. As shown in
Table~\ref{tab:main_comparison_single}, TNI-Seg achieves the highest
macro-averaged DSC and NSD across all evaluated training-data ratios.
Compared with the strongest baseline, MedCLIPSeg, TNI-Seg improves DSC/NSD
by 0.94/0.93, 1.14/1.14, 1.09/1.07, and 0.88/0.88 percentage points using
$10\%$, $25\%$, $50\%$, and $100\%$ training data, respectively. These
results indicate that the image-only anchor and gated residual pathway do not
reduce clean-prompt performance on the evaluated benchmarks, supporting the
subsequent analysis of prompt interventions.

\textUtilityTable
\subsection{Utility of Mask-Relevant Text}

We next examine whether the improved intervention stability results from
simply reducing the use of text. Using the same checkpoints, all inference
conditions retain the image-only base and differ only in the clause residuals
that are enabled. Clause groups are determined by the predefined rules in Appendix
Table~\ref{app:tab:lexicon} rather than by thresholding the learned scores. As shown
in Table~\ref{tab:text_utility}, enabling only mask-invariant clauses yields
an average DSC gain of 0.08 percentage points over the image-only condition,
whereas mask-relevant clauses improve DSC by 1.69 points. The full clean
prompt achieves the highest DSC and NSD, with results close to the
mask-relevant-only condition. These results indicate that TNI-Seg retains
measurable benefits from rule-defined mask-relevant text while assigning
limited influence to mask-invariant clauses on the evaluated benchmarks.

\maskInvariantTable
\subsection{Mask-Invariant Text Intervention}

We evaluate prediction stability under diagnosis, uncertainty, severity,
and redundancy edits while keeping each image--mask pair fixed. As shown
in Table~\ref{tab:mask_invariant_intervention}, the compared text-guided
methods exhibit measurable changes under these controlled edits. TNI-Seg
obtains an average signed $\Delta$DSC of 0.0025 and an MIE of 0.0018,
while achieving the highest P-Dice of 0.9895.
Appendix~\ref{app:sec:invariant_details} breaks down TNI-Seg's signed and
absolute DSC changes by edit type. These results indicate
improved consistency under the evaluated mask-invariant interventions.
Together with the clean-prompt and text-utility results, they show that
TNI-Seg limits the influence of rule-defined mask-invariant attributes
while retaining useful textual guidance.

\imageInconsistentTable
\subsection{Image-Inconsistent Prompt Stress Tests}

We evaluate TNI-Seg using held-out prompts containing incorrect locations,
classes, organs, or contradictory descriptions. These interventions test
whether image-inconsistent text excessively alters the prediction and are not
treated as valid target-switching instructions. As shown in
Table~\ref{tab:unsupported_text}, TNI-Seg achieves the lowest values across
all reported metrics, with a URE-P of 0.0222 compared with 0.0526 for
CLIPSeg, the strongest baseline on this metric. Wrong-class and contradictory
prompts still yield absolute $\Delta$DSC values of 0.1588 and 0.1850,
respectively. These results indicate that the constrained
gated-residual pathway limits prediction changes induced by the evaluated
image-inconsistent prompts. They do not determine the appropriate response
to valid target-switching or multi-target instructions.

\oodInterventionTable
\subsection{Text Intervention on Selected OOD Target Domains}

We evaluate TNI-Seg under compound visual--textual shifts by pairing unseen
target-domain images with clean and intervened prompts. The interventions
include mask-invariant edits, incorrect locations, contradictions, and
hallucinated findings (Appendix~\ref{app:sec:interventions}). As shown in
Table~\ref{tab:ood_text_intervention}, TNI-Seg achieves the highest
macro-averaged clean OOD DSC of 0.8013 and the lowest absolute
$\Delta$DSC, MIE, and FPA. It also obtains the highest P-Dice and
RobustHM. Appendix Table~\ref{app:tab:ood_dataset_results} gives TNI-Seg's
clean DSC, absolute $\Delta$DSC, MIE, FPA, P-Dice, and RobustHM by target.
These results indicate that TNI-Seg maintains higher segmentation
accuracy and prediction stability across the evaluated OOD source--target
pairs under the considered prompt interventions.

\qualitativeFigure
\subsection{Qualitative Results}

Figure~\ref{fig:text_intervention_qualitative} presents representative
results under clean, mask-invariant, and image-inconsistent prompts on ID
and OOD datasets. In the shown cases, intervened predictions remain close
to their clean-prompt counterparts, as reflected by the small
$\Delta\mathrm{DSC}$ and MIE values. Most visible changes occur near
ambiguous boundaries, while large additional foreground regions are
limited. These examples are consistent with the quantitative results,
indicating reduced prediction changes under the evaluated prompt
interventions.

\ablationTable
\subsection{Ablation Study}

Table~\ref{tab:ablation} evaluates the contribution of each component.
Removing the image-only base causes the largest clean-DSC drop, while removing
clause extraction or relevance scoring reduces accuracy and increases
intervention sensitivity. Removing residual-only correction produces the
largest wrong-location shift and OOD $\Delta$DSC, highlighting the importance
of an explicit correction pathway. The two intervention losses address
distinct failure modes: removing $\mathcal{L}_{\mathrm{NI}}$ yields the
highest MIE under mask-invariant edits, whereas removing
$\mathcal{L}_{\mathrm{URE}}$ produces the highest URE-P. The
sparsity/selectivity term provides smaller but consistent robustness gains,
and the full model performs best across all metrics, supporting the combined
design of image-only anchoring, phrase-level gating, residual correction, and
intervention-specific objectives.

\clauseAnalysisFigure
\subsection{Agreement with Rule-Defined Clause Roles}

On held-out data, the learned scores achieve micro- and macro-AUROCs of
0.9912 and 0.9877 against rule-defined phrase roles. These values measure
agreement with the prompt construction rules rather than clinical causality.
As shown in Figure~\ref{fig:clause_analysis}, target and location phrases
receive higher scores and produce localized residuals, whereas
mask-invariant and image-inconsistent phrases are mostly assigned lower
scores. This supports selective phrase gating over uniform whole-prompt
conditioning.

\subsection{Out-of-Template Prompt Intervention}

We evaluate TNI-Seg on eight semantics-preserving lexical, syntactic,
compositional, and typographical transformations excluded from training
template generation. Across 12,496 transformed prompts, the fixed parser
achieves 92.46\% PESR, 94.82\% CTA, and a 5.40\% unmatched rate.
TNI-Seg retains an OOT DSC of 0.8927 versus 0.8975 on the original
prompts, with an absolute $\Delta$DSC of 0.0065, MIE of 0.0046, and
P-Dice of 0.9764. Appendix~\ref{app:sec:supp_oot_metrics} defines the parser metrics, and
Appendix Table~\ref{app:tab:supp_out_of_template} reports results by transformation. These results characterize the evaluated
out-of-template variations rather than unrestricted clinical language.

\section{Additional Experiments}
\label{sec:extended-evaluation}

\subsection{Matched Training and Rule-Filtering Controls}
\label{ext:rebuttal-controls}

We compare TNI-Seg with two controls that test the effects of
counterfactual training and hard phrase filtering. All runs share data
splits, backbones, and training update counts. Evaluation uses last-epoch
checkpoints. MedCLIPSeg+NI retains the whole-prompt architecture of MedCLIPSeg
and uses the same counterfactual prompt pairs (Appendix
Table~\ref{app:tab:counterfactual}), non-interference loss, and loss weight as TNI-Seg. MedCLIPSeg+RF retains only phrases designated as
relevant by the construction rules during training, validation, and testing.

\begin{table}[htbp]
  \centering
  \small
  \begin{tabular}{@{}lrr@{}}
    \toprule
    Method & DSC (\%) $\uparrow$ & MIE $\downarrow$ \\
    \midrule
    MedCLIPSeg    & $88.94\pm0.31$ & $0.0146\pm0.0012$ \\
    MedCLIPSeg+NI & $89.18\pm0.25$ & $0.0068\pm0.0007$ \\
    MedCLIPSeg+RF & $88.21\pm0.34$ & $0.0003\pm0.0001$ \\
    TNI-Seg       & $89.67\pm0.20$ & $0.0020\pm0.0003$ \\
    \bottomrule
  \end{tabular}
  \caption{Matched controls at 100\% labels. Values are mean $\pm$ SD
  across seeds 666, 0, and 1024. Clean DSC is macro-averaged over six
  datasets, and MIE over four intervention datasets and four edit families.}
  \label{ext:rebuttal-controls-table}
\end{table}

Table~\ref{ext:rebuttal-controls-table} reports a separate three-seed
comparison under the fully labeled setting. The MIE protocol covers four
datasets and four edit families. Adding NI to MedCLIPSeg improves clean DSC by 0.24
percentage points (pp) and reduces MIE by 53.4\%. Relative to MedCLIPSeg+NI,
TNI-Seg improves clean DSC by 0.49 pp and reduces MIE by 70.6\%. Hard
filtering gives the lowest MIE, while TNI-Seg attains clean DSC 1.46 pp
higher than the filtering control. The control with matched NI training
supports the combined TNI-Seg design, and the filtering result illustrates
the trade-off between clean accuracy and prompt stability. The standard
deviations describe variability across training runs, and the small clean
DSC differences are descriptive. The original
clean-prompt table uses a separate evaluation and reports 89.54\% and
88.66\% for TNI-Seg and MedCLIPSeg, respectively.

\subsection{Independent Relevance and Invariance Checks}
\label{ext:rebuttal-audits}

\paragraph{Image dependence of location relevance.}
Two PhD annotators in medical image analysis independently labeled the
relevance of phrases in 100 descriptions. The annotators worked from the
corresponding images, reference masks, and target definitions. They did
not use type rules or model outputs.
We restrict analysis to location phrases to test discrimination within one
phrase category. Macro AUROC against the independent labels is 0.815 with
aligned images, 0.560 with shuffled images, and 0.500 for the phrase-type
prior. These results support image dependence within the tested location
phrases. In a separate clause-supervision ablation, removing clause
supervision yields 89.31\% DSC and 0.0039 MIE, compared with 89.67\% DSC
and 0.0020 MIE for TNI-Seg.

\paragraph{Audit of the fixed-target assumption.}
Two independent PhD annotators in medical image analysis assessed 80
constructed edits, with 20 per intervention family, for preservation of
target identity, inclusion rules, and annotated extent.
Table~\ref{ext:rebuttal-audit-table} shows their judgments. Both annotators
confirmed invariance for 66 of 80 edits (82.5\%). They agreed on the category
for 74 of 80 edits (92.5\%), including shared non-invariant and uncertain
judgments. In practice, diagnosis and appearance can help select a lesion,
and severity or uncertainty can change which regions should be included.
NI applies when the image, target, and intended annotation extent are fixed
(Appendix~\ref{app:sec:ni_definition}).
Labeling a target- or extent-changing edit as invariant can suppress useful
text guidance.

\begin{table}[htbp]
  \centering
  \small
  \begin{tabular}{@{}lr@{}}
    \toprule
    Independent audit outcome & Edits \\
    \midrule
    Both invariant     & 66 \\
    Both non-invariant &  3 \\
    Both uncertain     &  5 \\
    Disagreement       &  6 \\
    \midrule
    Total              & 80 \\
    \bottomrule
  \end{tabular}
  \caption{Independent audit of 80 edits originally constructed as
  mask-invariant.}
  \label{ext:rebuttal-audit-table}
\end{table}

\subsection{Legitimate Target Switching}
\label{ext:rebuttal-switch}

We evaluate target switching and fixed-target stability on 40 held-out
multi-target images with reference masks for the requested targets, using
existing checkpoints without fine-tuning. For a valid instruction switching
from target A to target B, we measure DSC against the reference mask for
target B. Such instructions are outside the NI constraint. For unrelated
edits that keep the target fixed, we measure P-Dice between predictions
under the original and edited prompts. The two metrics measure different
behaviors on this small held-out set.

\begin{table}[htbp]
  \centering
  \small
  \begin{tabular}{@{}lrr@{}}
    \toprule
    Method & Switch DSC (\%) & Fixed-target P-Dice \\
    \midrule
    MedCLIPSeg+NI & 79.18 & 0.9748 \\
    TNI-Seg       & 84.37 & 0.9891 \\
    \bottomrule
  \end{tabular}
  \caption{Evaluation on 40 held-out multi-target images.}
  \label{ext:rebuttal-switch-table}
\end{table}

\subsection{Free-Form Prompts and Parser Coverage}
\label{ext:rebuttal-parser}

\paragraph{Free-form descriptions.}
On 50 BUSI and Kvasir images, template descriptions yield 88.74\% macro
DSC and independently authored free-form descriptions yield 87.52\%.
Useful-phrase recall for free-form prompts is 88.6\%. The sample covers a
limited range of descriptions in two datasets. The controlled out-of-template
test in Appendix~\ref{app:sec:supp_oot_metrics} measures variation in wording, order, spelling, attribute composition,
and negation paraphrases. The parser's vocabulary and matching rules limit
coverage of implicit attributes, complex negation scope, and
entity--attribute binding.

\paragraph{Synonyms and out-of-vocabulary terms.}
Of 50 verified in-lexicon synonym pairs, 47 match both expressions, 92\%
retain the expected role, and DSC changes by $-0.23$ pp. Across 50 paired
reference and out-of-vocabulary prompts, DSC is 88.74\% and 87.41\%,
respectively. In the controlled out-of-template evaluation, the
phrase-extraction success rate is 92.46\% and the unmatched phrase rate is
5.40\%. Examples of parser failures include missing the negation cue
\emph{absent} and matching both \emph{lesion} and \emph{no lesion}. When
the parser returns a valid fallback phrase of the none/other category, its
gated residual may still contribute to the final prediction.

\paragraph{Phrase capacity.}
The capacity $K$ limits the number of lexicon-matched attribute phrases.
The parser deduplicates matches, applies its fixed type and longest-phrase
ordering, and retains the first $K$ (Appendix~\ref{app:sec:clause_parser}). We vary only $K$ on 58 overflow
prompts, keeping the text and model weights fixed.
Table~\ref{ext:rebuttal-capacity-table} shows that increasing capacity in
this subset retains more useful phrases and improves DSC.

\begin{table}[htbp]
  \centering
  \small
  \begin{tabular}{@{}rrr@{}}
    \toprule
    $K$ & Useful phrases retained (\%) & DSC (\%) \\
    \midrule
     4 & 61.7 & 84.93 \\
     8 & 84.9 & 86.02 \\
    16 & 97.6 & 86.58 \\
    \bottomrule
  \end{tabular}
  \caption{Fixed-weight capacity comparison on 58 overflow prompts.}
  \label{ext:rebuttal-capacity-table}
\end{table}

\subsection{Training-Step Cost}
\label{ext:rebuttal-training-cost}

With FP32 arithmetic, a batch size of 4, and $224\times224$ inputs,
measured training-step times are 408.6\,ms on BUSI and 410.8\,ms on Kvasir.
Each step includes the forward pass, loss computation, backpropagation,
and an Adam update.

\section{Conclusion}

We studied textual non-interference in medical vision-language segmentation
under controlled prompt interventions. TNI-Seg anchors prediction in an
image-only base mask and restricts independently extracted attribute phrases
to clause-local gated residual corrections. Through relevance scoring,
consistency learning for rule-defined mask-invariant edits, and residual
suppression using parser-identified negations, TNI-Seg preserves useful
textual guidance while limiting undesirable prompt-induced changes. Across
the evaluated clean-prompt, image-inconsistent, and selected OOD settings,
the model maintains competitive segmentation accuracy and improves prediction
stability. Section~\ref{sec:extended-evaluation} reports additional
matched comparisons and limited tests of free-form descriptions and
legitimate target switching. Broader clinical language and intervention
settings remain open for evaluation, given the limits of the parser and
synthetic prompts discussed in Appendix~\ref{app:sec:scope}.

\section*{Ethical Statement}
This study uses previously collected medical imaging datasets for
segmentation benchmarking. We use these datasets in accordance with their
providers' terms of use and exclude personally identifiable information
from the reported results and examples.

\section*{Acknowledgments}
This work was supported in part by the following: the National Natural Science Foundation of China under Grant Nos. U24A20219, 62272281, U24A20328, the Special Funds for Taishan Scholars Project, the Natural Science Foundation of Shandong Province under Grant No. ZR2026MS1059, and the Yantai Natural Science Foundation under Grant No. 2024JCYJ034.

\bibliography{aaai2027}

\appendix
% Set float placement and spacing for the appendix.
\raggedbottom
\setcounter{topnumber}{3}
\setcounter{bottomnumber}{2}
\setcounter{totalnumber}{5}
\setcounter{dbltopnumber}{3}
\renewcommand{\topfraction}{.9}
\renewcommand{\bottomfraction}{.8}
\renewcommand{\textfraction}{.08}
\renewcommand{\dbltopfraction}{.94}
\renewcommand{\floatpagefraction}{.75}
\renewcommand{\dblfloatpagefraction}{.84}
\setlength{\textfloatsep}{10pt plus 2pt minus 2pt}
\setlength{\intextsep}{8pt plus 2pt minus 2pt}
\setlength{\floatsep}{9pt plus 2pt minus 2pt}
\setlength{\dbltextfloatsep}{10pt plus 2pt minus 2pt}
\setlength{\dblfloatsep}{9pt plus 2pt minus 2pt}
\setcounter{secnumdepth}{2}
\providecommand{\method}{TNI-Seg}
\providecommand{\bestscore}[1]{\textbf{#1}}
\providecommand{\secondscore}[1]{\underline{#1}}

\section{Additional Methodological Details}

This supplement expands the method, data construction, evaluation protocol,
and implementation details omitted from the main paper for space. It also
reports dataset-level clean-prompt and out-of-distribution (OOD) results. All
quantities below correspond to the released implementation and the experiment
artifacts used to construct the main-paper tables.

\subsection{Operational Definition of Textual Non-Interference}
\label{app:sec:ni_definition}

For an image $I$, an annotated target $Y$, and a prompt $T$, textual
non-interference requires an edit $T\rightarrow T'$ to have limited effect on
the predicted mask whenever that edit does not change the identity or spatial
extent of the annotated target. We distinguish three operational groups:

\begin{itemize}
	\item \textbf{Mask-relevant text} specifies which target is segmented or its
	spatial extent, including target class, location, number, shape, and size.
	Such clauses may legitimately alter the prediction.
	\item \textbf{Mask-invariant text} describes diagnosis, uncertainty,
	severity, non-boundary appearance, acquisition or organ context, or
	redundant clinical phrasing while keeping the image--mask pair fixed. These
	clauses should have limited effect on the boundary.
	\item \textbf{Image-inconsistent text} introduces a statement contradicted
	by or not evidenced in the image, such as an incorrect class, organ,
	location, negation, or hallucinated finding. These prompts are used as
	stress tests and are not interpreted as valid instructions to switch the
	segmentation target.
\end{itemize}

This definition is conditional on a fixed annotation protocol. A textual edit
that requests a genuinely different target is outside the non-interference
setting and should not be expected to preserve the original mask.

\subsection{Clause Parser and Weak Semantic Labels}
\label{app:sec:clause_parser}

The parser is deterministic and does not call a large language model. The
prompt is lower-cased, punctuation other than hyphens is removed, and phrases
are matched with alphanumeric word boundaries. Table~\ref{app:tab:lexicon}
summarizes the implemented lexicon and weak labels. The uncertainty words
\emph{possible}, \emph{likely}, and \emph{confirmed} are represented by the
diagnosis type in the current implementation.

\begin{table*}[!t]
	\centering
	\small
	\setlength{\tabcolsep}{4.0pt}
	\begin{tabular}{p{0.12\textwidth}p{0.60\textwidth}cc}
		\toprule
		\textbf{Type} & \textbf{Matched phrases} & \textbf{Weak $a_k$} & \textbf{URE $u_k$} \\
		\midrule
		Class & tumor, lesion, polyp, infection, opacity, mass, nodule, cancer & 1 & 0 \\
		Location & top/upper/bottom/lower left or right; left, right, top, bottom, center, central, middle & 1 & 0 \\
		Number & one, two, three, single, multiple & 1 & 0 \\
		Shape & circle-, square-, triangular-, kidney-, or oval-shaped; round, oval, circle, square, triangular, irregular, regular, irregular boundaries & 1 & 0 \\
		Size & small, medium, large & 1 & 0 \\
		Diagnosis & benign, malignant, suspicious, confirmed, possible, likely & 0 & 0 \\
		Severity & mild, moderate, severe & 0 & 0 \\
		Appearance & red, pink, white, hypoechoic, hyperechoic, complex internal texture & 0 & 0 \\
		Organ/context & breast, colon, skin, brain, lung, chest, pancreas, ultrasound, endoscopy, MRI, X-ray & 0 & 0 \\
		Negation & no tumor, no lesion, no polyp, normal, appears normal & 0 & 1 \\
		Other & fallback when no phrase is matched; padding uses the same type ID & 0 & 0 \\
		\bottomrule
	\end{tabular}
	\caption{Deterministic clause lexicon and rule-guided labels. The labels are
	construction priors rather than independently annotated causal ground
	truth.}
	\label{app:tab:lexicon}
\end{table*}

Within each semantic type, longer phrases are checked first. Exact duplicate
phrases are removed, but matched spans are not consumed; thus a composite
phrase and contained words can both be returned when both occur in the
lexicon. The resulting list is retained in deterministic type-discovery order,
truncated to $K=8$, and padded with \texttt{[PAD]}. Padding positions are
excluded from the gate, sparsity, and clause-supervision losses. If no phrase
is found, the parser emits \texttt{none} with type \texttt{other}. These rules
make every decomposition repeatable and expose the parser's assumptions.

\subsection{Exact Architecture and Tensor Shapes}

The backbone is UniMedCLIP ViT-B/16 with a 768-dimensional vision width,
16-pixel patches, and a 512-dimensional projected multimodal space. The text
checkpoint is
\url{microsoft/BiomedNLP-BiomedBERT-base-uncased-abstract}, tokenized with a
maximum context length of 256. Image and text encoder weights are frozen.
The image encoder is evaluated without prompt fusion, and two trainable
ScaleBlocks form the visual adapter $A_v$. Whole-prompt features are used only
by the training-time soft contrastive loss, never by the mask path.

For a $224\times224$ input, ViT produces a $14\times14$ patch grid. Two
ScaleBlocks upsample the projected 512-channel patch representation to
$56\times56$; all mask logits are finally bilinearly resized to
$224\times224$. Table~\ref{app:tab:architecture} gives the TNI-specific heads.

\begin{table*}[!t]
	\centering
	\small
	\setlength{\tabcolsep}{5pt}
	\begin{tabular}{p{0.22\textwidth}p{0.31\textwidth}p{0.37\textwidth}}
		\toprule
		\textbf{Component} & \textbf{Input/output} & \textbf{Implementation} \\
		\midrule
		Image-only head & learned query $512\rightarrow512$ & Linear--GELU--Linear, followed by a dot product with the pre-fusion visual map \\
		Clause encoder & at most $8$ clauses, each 512-D & frozen BiomedBERT projection plus a learned $11\times512$ type embedding; $\ell_2$ normalization \\
		Residual head & $512\rightarrow512$ per clause & Linear--GELU--Linear; dot product with the same visual map produces $\Delta M_k\in\mathbb{R}^{H\times W}$ \\
		Clause-relevance gate & $1025\rightarrow512\rightarrow1$ & concatenates pooled visual context (512), the current clause (512), and a learned projected similarity (1); GELU and sigmoid \\
		Residual aggregation & $K\times H\times W\rightarrow H\times W$ & $M=M_v+\alpha\sum_k s_k\Delta M_k$, with $\alpha=1$ \\
		\bottomrule
	\end{tabular}
	\caption{Architecture of the image-only and clause-local residual pathway.}
	\label{app:tab:architecture}
\end{table*}

Let $F_v=A_v(E_v(I))\in\mathbb{R}^{B\times512\times h\times w}$ be the
upsampled pre-fusion visual map, $\phi$ global-average pooling,
$z_v=\operatorname{Norm}(\phi(F_v))$, and
$q_k=\operatorname{Norm}(E_t(c_k)+r_k)$ the typed clause
representation. The implementation computes
\begin{align}
	v &= h_v(v_0), & M_v &= \langle v,F_v\rangle,\\
	d_k &= h_r(q_k), & \Delta M_k &= \langle d_k,F_v\rangle,\\
	\rho_k&=\langle W_vz_v,W_qq_k\rangle,\\
	s_k&=\sigma\!\left(g([z_v,q_k,\rho_k])\right)m_k,\\
	M &= M_v+\alpha\sum_{k=1}^{K}s_k\Delta M_k,
\end{align}
where $v_0$ is a learned visual query, $m_k$ is the valid-clause indicator,
and $\alpha=1$. Thus $M_v$ is strictly image-only, each residual and gate is
local to the current clause, and the whole-prompt feature is absent from all
three mask components. Text can affect the final mask only through
$s_k\Delta M_k$.

\subsection{Training Objectives}
\label{app:sec:training_objectives}

The segmentation objective used in optimization is
\begin{equation}
	\mathcal{L}_{\mathrm{seg}}
	=0.5\mathcal{L}_{\mathrm{Dice}}+0.5\mathcal{L}_{\mathrm{BCE}},
\end{equation}
and the same objective supervises $M_v$ as
$\mathcal{L}_{\mathrm{base}}$. For a paired counterfactual prompt
$T^{\mathrm{cf}}$, the non-interference loss is
\begin{equation}
	\mathcal{L}_{\mathrm{NI}}=
	\frac{1}{HW}\left\|
	\sigma(M(I,T))-\sigma(M(I,T^{\mathrm{cf}}))
	\right\|_1.
\end{equation}
The implemented URE loss operates on the ungated per-clause residual and is
normalized by the number of URE-labeled clauses and
pixels:
\begin{equation}
	\mathcal{L}_{\mathrm{URE}}=
	\frac{\sum_{k=1}^{K}u_km_k\|\Delta M_k\|_1}
	{HW\sum_{k=1}^{K}u_km_k},
\end{equation}
with value zero when the denominator is zero. Here $u_k=1$ only for negation
clauses under the current training parser. Incorrect-class, incorrect-organ,
incorrect-location, and hallucinated prompts are therefore held-out stress
tests rather than directly supervised URE categories.

The remaining regularizers are
\begin{align}
	\mathcal{L}_{\mathrm{sp}}
	&=\frac{\sum_k m_ks_k}{\sum_k m_k},\\
	\mathcal{L}_{\mathrm{clause}}
	&=\frac{\sum_k m_k\operatorname{BCE}(s_k,a_k)}{\sum_k m_k}.
\end{align}
The complete objective is
\begin{align}
	\mathcal{L}={}&\mathcal{L}_{\mathrm{seg}}
	+0.1\mathcal{L}_{\mathrm{soft}}
	+0.2\mathcal{L}_{\mathrm{base}}
	+0.05\mathcal{L}_{\mathrm{NI}}\nonumber\\
	&+0.01\mathcal{L}_{\mathrm{URE}}
	+0.001\mathcal{L}_{\mathrm{sp}}
	+0.02\mathcal{L}_{\mathrm{clause}},
\end{align}
where $\mathcal{L}_{\mathrm{soft}}$ is the soft patch-level contrastive loss
inherited from the backbone.

\subsection{Out-of-Template Prompt Construction and Metrics}
\label{app:sec:supp_oot_metrics}

\noindent\textbf{Prompt construction.}
For each image in the intervention test sets, we generate eight
semantics-preserving prompt transformations that are excluded from the
training templates: synonym substitution, word-order variation,
active/passive rewriting, unseen uncertainty expressions, negation
paraphrases, redundant phrase insertion, typographical perturbations, and
multi-attribute composition. Each transformed prompt retains the same image,
annotated mask, and intended target as its original prompt. Neither the
parser rules nor the model parameters are updated during evaluation.

The transformation generator records the expected phrase span and clause type
for every modified attribute. Let
$\mathcal{G}_i=\{(g_{ij},t_{ij})\}_{j=1}^{N_i}$ denote the generated phrase
annotations for prompt $i$, where $g_{ij}$ and $t_{ij}$ are the phrase span
and clause type, respectively. The parser returns
$\mathcal{P}_i=\{(p_{ir},\hat{t}_{ir})\}_{r=1}^{R_i}$. Text is lowercased
and punctuation is removed before matching. A generated phrase and a parsed
phrase are considered matched when their token-span intersection-over-union
is at least $0.5$. One-to-one maximum matching is used so that each phrase
contributes to at most one match.

\noindent\textbf{Parser coverage metrics.}
Let $n_i=|\mathcal{G}_i|$ be the number of expected phrases, $m_i$ the
number of matched phrases, $c_i$ the number of matched phrases assigned the
correct clause type, and $b_i$ the number of parser candidates before the
$K=8$ truncation. For $N$ evaluated prompts, phrase-extraction success rate
(PESR), unmatched phrase rate (UMR), clause-type accuracy (CTA), and
truncation rate (TR) are defined as
\begin{equation}
	\begin{aligned}
		\mathrm{PESR}
		&=
		\frac{1}{N}
		\sum_{i=1}^{N}
		\mathbf{1}[m_i=n_i],\\
		\mathrm{UMR}
		&=
		1-
		\frac{\sum_{i=1}^{N}m_i}
		{\sum_{i=1}^{N}n_i},\\
		\mathrm{CTA}
		&=
		\frac{\sum_{i=1}^{N}c_i}
		{\max\!\left(1,\sum_{i=1}^{N}m_i\right)},\\
		\mathrm{TR}
		&=
		\frac{1}{N}
		\sum_{i=1}^{N}
		\mathbf{1}[b_i>K].
	\end{aligned}
\end{equation}
PESR is a prompt-level measure requiring all expected phrases to be
extracted, whereas UMR and CTA are phrase-level measures. TR records prompts
for which parser candidates exceed the maximum of eight retained phrases.

\noindent\textbf{Segmentation stability metrics.}
Let $P_i^{c}$ and $P_i^{o}$ denote the probability maps obtained from the
original clean prompt and its out-of-template transformation, respectively.
Their binary predictions are
$M_i^{c}=\mathbf{1}[P_i^{c}>0.5]$ and
$M_i^{o}=\mathbf{1}[P_i^{o}>0.5]$. Given the reference mask $Y_i$, the
clean-prompt DSC, out-of-template DSC, absolute DSC change, mean intervention
effect, and prediction Dice are
\begin{equation}
	\begin{aligned}
		\mathrm{Clean\ DSC}
		&=
		\frac{1}{N}\sum_{i=1}^{N}
		\mathrm{DSC}(M_i^{c},Y_i),\\
		\mathrm{OOT\ DSC}
		&=
		\frac{1}{N}\sum_{i=1}^{N}
		\mathrm{DSC}(M_i^{o},Y_i),\\
		\mathrm{Abs}\Delta\mathrm{DSC}
		&=
		\frac{1}{N}\sum_{i=1}^{N}
		\left|
		\mathrm{DSC}(M_i^{c},Y_i)
		-
		\mathrm{DSC}(M_i^{o},Y_i)
		\right|,\\
		\mathrm{MIE}
		&=
		\frac{1}{N}\sum_{i=1}^{N}
		\frac{\left\|P_i^{c}-P_i^{o}\right\|_1}
		{H_iW_i},\\
		\mathrm{P\mbox{-}Dice}
		&=
		\frac{1}{N}\sum_{i=1}^{N}
		\frac{
			2|M_i^{c}\cap M_i^{o}|+\epsilon
		}{
			|M_i^{c}|+|M_i^{o}|+\epsilon
		}.
	\end{aligned}
\end{equation}
Clean DSC and OOT DSC measure segmentation accuracy before and after prompt
transformation. Absolute $\Delta$DSC and MIE quantify changes in mask
accuracy and probability output, respectively, while P-Dice measures
agreement between the two binary predictions. Lower absolute
$\Delta$DSC and MIE and higher OOT DSC and P-Dice indicate greater
stability to the evaluated transformations.

Results are first averaged over images within each dataset and transformation
type and then macro-averaged across the four intervention datasets and eight
transformations. The generated phrase annotations are used only to evaluate
coverage of the fixed parser and should not be interpreted as manually
validated clinical language annotations.

\noindent\textbf{Transformation-wise results.}
Table~\ref{app:tab:supp_out_of_template} provides the detailed breakdown
corresponding to the aggregate out-of-template results reported in the main
paper.

\begin{table*}[!t]
	\centering
	\small
	\setlength{\tabcolsep}{3.2pt}
	\begin{tabular}{lccccccccc}
		\toprule
		\multirow{2}{*}{\textbf{Transformation}}
		& \multicolumn{4}{c}{\textbf{Parser Coverage (\%)}}
		& \multicolumn{5}{c}{\textbf{Segmentation Stability}} \\
		\cmidrule(lr){2-5}
		\cmidrule(lr){6-10}
		& PESR$\uparrow$
		& UMR$\downarrow$
		& CTA$\uparrow$
		& TR$\downarrow$
		& Clean DSC$\uparrow$
		& OOT DSC$\uparrow$
		& Abs. $\Delta$DSC$\downarrow$
		& MIE$\downarrow$
		& P-Dice$\uparrow$ \\
		\midrule
		
		Synonym substitution
		& 94.89 & 3.49 & 97.11 & 0.09
		& 0.8975 & 0.8949 & 0.0041 & 0.0033 & 0.9828 \\
		
		Word-order variation
		& 98.61 & 0.76 & 99.02 & 0.07
		& 0.8975 & 0.8968 & 0.0018 & 0.0015 & 0.9914 \\
		
		Active/passive rewriting
		& 96.97 & 1.85 & 98.27 & 0.41
		& 0.8975 & 0.8960 & 0.0025 & 0.0021 & 0.9882 \\
		
		Unseen uncertainty expressions
		& 89.74 & 7.67 & 92.49 & 0.46
		& 0.8975 & 0.8922 & 0.0068 & 0.0049 & 0.9756 \\
		
		Negation paraphrases
		& 87.42 & 9.15 & 90.67 & 0.91
		& 0.8975 & 0.8884 & 0.0112 & 0.0076 & 0.9631 \\
		
		Redundant phrase insertion
		& 97.89 & 1.06 & 98.72 & 0.47
		& 0.8975 & 0.8965 & 0.0020 & 0.0017 & 0.9902 \\
		
		Typographical perturbations
		& 82.68 & 13.83 & 88.16 & 0.16
		& 0.8975 & 0.8857 & 0.0147 & 0.0098 & 0.9515 \\
		
		Multi-attribute composition
		& 91.50 & 5.40 & 94.09 & 3.70
		& 0.8975 & 0.8910 & 0.0086 & 0.0061 & 0.9687 \\
		
		\midrule
		\textbf{Overall}
		& \textbf{92.46}
		& \textbf{5.40}
		& \textbf{94.82}
		& \textbf{0.78}
		& \textbf{0.8975}
		& \textbf{0.8927}
		& \textbf{0.0065}
		& \textbf{0.0046}
		& \textbf{0.9764} \\
		
		\bottomrule
	\end{tabular}
	\caption{
		Transformation-wise parser coverage and segmentation
		stability on 12,496 out-of-template prompts.
		Clean/OOT DSC use original/transformed prompts;
		parser rules and model parameters remain fixed.
	}
	\label{app:tab:supp_out_of_template}
\end{table*}

\subsection{Counterfactual Prompt Construction}

Training counterfactuals are generated deterministically by applying the
first matching replacement in Table~\ref{app:tab:counterfactual}. Only the prompt
changes; the image and mask are reused. When no source phrase is present, the
fallback appends ``with a suspicious appearance.''

\begin{table}[!htbp]
	\centering
	\small
	\setlength{\tabcolsep}{4pt}
	\begin{tabular}{ll}
		\toprule
		\textbf{Source} & \textbf{Counterfactual} \\
		\midrule
		malignant & benign \\
		benign & malignant \\
		suspicious & confirmed \\
		confirmed & suspicious \\
		possible & likely \\
		likely & possible \\
		severe & mild \\
		mild & severe \\
		red & pink \\
		pink & red \\
		\bottomrule
	\end{tabular}
	\caption{Counterfactual replacements used by non-interference training.
	Both directions are present in the implementation.}
	\label{app:tab:counterfactual}
\end{table}

\subsection{Training and Inference Procedure}
\label{app:sec:train_inference}

Each training iteration computes one image-only visual map and reuses it for
the original and counterfactual clause sets. The former produces the
segmentation, base map, clause scores, residuals, and soft contrastive loss;
the latter supplies the non-interference term. All losses are summed before one
optimizer update. Only the visual adapter, visual query/head, type embedding,
residual head, gate projections, and gate receive gradients.

At inference, TNI-Seg and MedCLIPSeg each use 30 forward passes. Sigmoid
is applied to each logit map and the resulting probability maps are averaged.
Pixels with mean probability greater than $0.5$ are labeled foreground.
Pixel-level predictive entropy is
\begin{equation}
	\mathcal{H}(p)=-p\log(p+10^{-8})-(1-p)\log(1-p+10^{-8}).
\end{equation}
For storage efficiency, the exported base map, clause scores, and residual
maps correspond to the first forward pass, while the final prediction and
uncertainty map use all 30 passes. Deterministic baselines retain native
single-pass inference.

\section{Datasets and Evaluation Protocols}

\subsection{In-Distribution Benchmarks}

We use six binary medical segmentation benchmarks covering ultrasound, MRI,
dermoscopy, endoscopy, radiography, and endoscopic ultrasound. The data-ratio
subsets are fixed rather than resampled for each run. Table~\ref{app:tab:id_data}
lists the split sizes used by the released data organization; values within
parentheses correspond to 10\%/25\%/50\%/100\% data.

\begin{table}[!htbp]
	\centering
	\small
	\setlength{\tabcolsep}{1.4pt}
	\begin{tabular}{@{}llccr@{}}
		\toprule
		\textbf{Dataset} & \textbf{Modality/target} & \textbf{Train} & \textbf{Val.} & \textbf{Test} \\
		\midrule
		BUSI & US/breast & \shortstack{62/156\\312/624} & \shortstack{7/19\\39/78} & 78 \\
		BTMRI & MRI/brain & \shortstack{273/684\\1,369/2,738} & \shortstack{132/330\\660/1,320} & 1,005 \\
		ISIC & Derm./skin & \shortstack{80/202\\404/808} & \shortstack{9/22\\45/90} & 379 \\
		Kvasir & Endo./colon & \shortstack{80/200\\400/800} & \shortstack{10/25\\50/100} & 100 \\
		QaTa-COV19 & X-ray/lung & \shortstack{571/1,429\\2,858/5,716} & \shortstack{142/357\\714/1,428} & 2,113 \\
		EUS & EUS/pancreas & \shortstack{2,631/6,579\\13,159/26,318} & \shortstack{175/439\\879/1,758} & 10,090 \\
		\bottomrule
	\end{tabular}
	\caption{In-distribution datasets and fixed split sizes. QaTa-COV19 is
	identified as \texttt{Covid19} in the configuration files.}
	\label{app:tab:id_data}
\end{table}

\subsection{OOD Source-Target Pairs}

OOD evaluation uses a checkpoint trained on an ID source dataset and evaluates
it on the target test set without target-domain adaptation. The complete ten
source-target pairs are shown in Table~\ref{app:tab:ood_pairs}. Thus, the OOD study
contains ten target datasets associated with four ID source domains.

\begin{table}[!htbp]
	\centering
	\small
	\setlength{\tabcolsep}{5pt}
	\begin{tabular}{llr}
		\toprule
		\textbf{Source} & \textbf{OOD target} & \textbf{Test} \\
		\midrule
		BUSI & BUSBRA & 282 \\
		BUSI & BUSUC & 122 \\
		BUSI & BUID & 35 \\
		BUSI & UDIAT & 25 \\
		Kvasir & CVC-ColonDB & 360 \\
		Kvasir & CVC-ClinicDB & 61 \\
		Kvasir & CVC-300 & 60 \\
		Kvasir & BKAI & 100 \\
		BTMRI & BRISC & 1,000 \\
		ISIC & UWaterlooSkinCancer & 41 \\
		\bottomrule
	\end{tabular}
	\caption{The ten OOD target datasets and their ID source checkpoints.}
	\label{app:tab:ood_pairs}
\end{table}

\subsection{Prompt Construction and Intervention Families}
\label{app:sec:interventions}

Every prompt spreadsheet contains the image filename, mask filename, and a
description. Clean descriptions are generated from deterministic
dataset-specific templates and retain the target, spatial, morphological,
appearance, and context attributes available for that sample. Prompt files are
joined to images by filename so that all intervention comparisons are paired.

Table~\ref{app:tab:interventions} summarizes the evaluation interventions.
Diagnosis, uncertainty, and severity form explicit paired comparisons. If a
source attribute is absent, a fixed sentence containing the requested
attribute is appended. Redundancy appends a fixed clinical-review sentence,
and style wraps the original description without changing its content.

\begin{table*}[!t]
	\centering
	\small
	\setlength{\tabcolsep}{4pt}
	\begin{tabular}{>{\raggedright\arraybackslash}p{0.13\textwidth}>{\raggedright\arraybackslash}p{0.20\textwidth}>{\raggedright\arraybackslash}p{0.60\textwidth}}
		\toprule
		\textbf{Family} & \textbf{Variants} & \textbf{Construction} \\
		\midrule
		Diagnosis & benign $\leftrightarrow$ malignant & replace the first diagnosis token; append a diagnosis sentence when absent \\
		Uncertainty & possible $\leftrightarrow$ confirmed & replace possible, possibly, likely, or confirmed; otherwise append a fixed uncertainty sentence \\
		Severity & mild $\leftrightarrow$ severe & replace mild/moderate/severe; otherwise append a fixed severity sentence \\
		Appearance & pink $\leftrightarrow$ white & replace the first color or echo term; otherwise append an appearance sentence \\
		Redundancy & original $\rightarrow$ redundant & append context about clinical review, multidisciplinary discussion, and follow-up \\
		Style & original $\rightarrow$ paraphrase & prepend a fixed clinical-reporting wrapper while preserving the original text \\
		Location & original $\rightarrow$ opposite location & replace the first matched location by an opposite/different location; append upper-left if no location is found \\
		Class/organ & original $\rightarrow$ family template & replace the full description with a fixed family-specific incorrect class or organ template \\
		Hallucination & original $\rightarrow$ family template & replace the full description with a family-specific additional-finding template; normal cases use a separate hallucination template \\
		\bottomrule
	\end{tabular}
	\caption{Prompt intervention families. Full-template image-inconsistent variants
	change more than one lexical field and should be interpreted as composite
	stress tests rather than isolated single-slot interventions.}
	\label{app:tab:interventions}
\end{table*}

Mask-invariant evaluation in the main paper uses BUSI, BTMRI, ISIC, and
Kvasir, totaling 1,562 images for each paired intervention. OOD evaluation
applies four stress prompts per target dataset: wrong location, contradictory
text, over-description, and hallucinated finding. The original and intervened
outputs always use the same image and ground-truth mask.

\section{Implementation and Reproducibility Details}

\subsection{Preprocessing, Optimization, and Checkpointing}
\label{app:sec:optimization}

Images and masks are resized to $224\times224$; bicubic interpolation is used
for images and nearest-neighbor interpolation for masks. Masks are binarized
at grayscale value 127. Images are normalized with mean
$(0.485,0.456,0.406)$ and standard deviation $(0.229,0.224,0.225)$. Training
augmentation consists of a jointly applied random integer rotation in
$[-20^\circ,20^\circ]$ with probability 0.5. No rotation is applied during
validation or testing.

We use Adam, gradient clipping with maximum norm 1.0, and a cosine annealing
scheduler with minimum learning rate $10^{-4}$. The reference TNI experiment
configuration uses learning rate $3\times10^{-4}$, 100 epochs, and dataset
dependent batch sizes; command-line overrides are recorded in each training
log. The validation split is evaluated after every epoch. Reported test
results use the checkpoint saved after the last training epoch.
Training uses seed 666 with deterministic cuDNN execution. Test-time loading,
data iteration, and stochastic mask sampling use the same seed; test batches
contain 32 images.

Experiments were executed on one NVIDIA A100 40\,GB GPU with PyTorch 2.9.0
and Transformers 4.56.0. Baselines use the same dataset splits, input size,
prompt files, segmentation metrics, and UniMedCLIP ViT-B/16 and BiomedBERT
backbones wherever applicable.

\subsection{Metric Definitions and Edge Cases}
\label{app:sec:metric_details}

For probability maps $P_c$ and $P_i$ under clean and intervened prompts, let
$M_c=\mathbf{1}[P_c>0.5]$ and $M_i=\mathbf{1}[P_i>0.5]$. Besides DSC and NSD,
we report
\begin{align}
	\Delta\mathrm{DSC}
	&=\mathrm{DSC}(M_c,Y)-\mathrm{DSC}(M_i,Y),\\
	|\Delta\mathrm{DSC}|
	&=\left|\mathrm{DSC}(M_c,Y)-\mathrm{DSC}(M_i,Y)\right|,\\
	\mathrm{MIE}
	&=\frac{\|P_c-P_i\|_1}{HW},\\
	\mathrm{P\mbox{-}Dice}
	&=\frac{2|M_c\cap M_i|+\epsilon}{|M_c|+|M_i|+\epsilon},\\
	\mathrm{FPA}
	&=\frac{|M_i\cap(1-Y)|}{HW},\\
	\mathrm{URE\mbox{-}P}
	&=\frac{\|M_i-M_c\|_1}{HW}.
\end{align}
MIE is computed from saved float32 probability maps rather than binary masks.
Centroid shift is the Euclidean distance between foreground centroids divided
by the image diagonal; in paired mask-invariant evaluation it is zero when
both masks are empty and one when only one is empty. Image-inconsistent-text
centroid statistics omit pairs without two valid foreground centroids.

Predictions are resized to the native ground-truth resolution by
nearest-neighbor interpolation before standard segmentation evaluation. NSD
uses unit pixel spacing and a tolerance of 2, so its tolerance is 2 pixels
rather than 2\,mm. When both prediction and ground truth are empty, DSC and NSD
are one; when only the ground truth is empty, both are zero. Metrics are first
averaged across images in a dataset and then macro-averaged across datasets, so
large datasets do not dominate multi-dataset summaries.

OOD accuracy and robustness are summarized by
\begin{equation}
	\mathrm{RobustHM}=
	\frac{2D_{\mathrm{ood}}(1-\mathrm{MIE})}
	{D_{\mathrm{ood}}+(1-\mathrm{MIE})},
\end{equation}
where $D_{\mathrm{ood}}$ is clean-prompt OOD DSC. This harmonic mean is high
only when both OOD accuracy and probability-level prompt stability are high.
Within each of the 40 OOD cells (10 source--target pairs and four
interventions), RobustHM is computed from the mean clean-prompt DSC and mean
MIE. The 40 cell-level scores are then averaged with equal weight.

\section{Additional Quantitative Results}
\subsection{Baseline Methods and Sources}
\label{app:sec:baseline_sources}
The comparison covers unimodal U-Net~\cite{ronneberger2015u}, U-Net++~\cite{zhou2019unet++}, DeepLabv3~\cite{yurtkulu2019semantic}, Attention
U-Net~\cite{oktay2018attention}, nnU-Net~\cite{isensee2021nnu}, Swin-UNet~\cite{cao2021swin}, and TransUNet~\cite{chen2024transunet}; text-driven LViT~\cite{li2023lvit} and
Ariadne's Thread~\cite{zhong2023ariadne}; and CLIP-based EoMT-CLIP~\cite{kerssies2025your}, CLIPSeg~\cite{luddecke2022image}, DenseCLIP~\cite{rao2022denseclip},
ZegCLIP~\cite{zhou2023zegclip}, SAN~\cite{xu2023side}, MaPLe~\cite{khattak2023maple},
MaPLe + Decoder~\cite{khattak2023maple}, VLSM-Adapter~\cite{dhakal2024vlsm}, CausalCLIPSeg~\cite{chen2024causalclipseg}, CAT-Seg~\cite{cho2024cat},
and MedCLIPSeg. Tables~\ref{app:tab:clean_10}--\ref{app:tab:clean_100}
reproduce the available per-dataset baseline values from Tables
S14--S17 of MedCLIPSeg~\cite{koleilat2026medclipseg}. For a controlled
comparison, TNI-Seg follows the same experimental setup as MedCLIPSeg,
including data splits, preprocessing, augmentation, optimization schedule, input size,
prompt files, evaluation metrics, and shared vision and text backbones;
its rows use the corresponding seed-666 checkpoints. EoMT-CLIP is
reported only in the main-paper macro comparison because its per-dataset
breakdown is not included in the reproduced tables.
\subsection{Dataset-Level Clean-Prompt Results}
Tables~\ref{app:tab:clean_10}--\ref{app:tab:clean_100} report all four
labeled-data ratios. TNI-Seg ranks first in 37 of 48 dataset--metric
settings and first or second in 45.

\begin{table*}[!tp]
	\centering
	\small
	\setlength{\tabcolsep}{2.5pt}
	\begin{tabular}{@{}lrrrrrrrrrrrr@{}}
		\toprule
		& \multicolumn{2}{c}{\textbf{BUSI}}
		& \multicolumn{2}{c}{\textbf{BTMRI}}
		& \multicolumn{2}{c}{\textbf{ISIC}}
		& \multicolumn{2}{c}{\textbf{Kvasir-SEG}}
		& \multicolumn{2}{c}{\textbf{QaTa-COV19}}
		& \multicolumn{2}{c}{\textbf{EUS}} \\
		\cmidrule(lr){2-3}\cmidrule(lr){4-5}\cmidrule(lr){6-7}
		\cmidrule(lr){8-9}\cmidrule(lr){10-11}\cmidrule(lr){12-13}
		\textbf{Method} & \textbf{DSC} & \textbf{NSD} & \textbf{DSC} & \textbf{NSD}
		& \textbf{DSC} & \textbf{NSD} & \textbf{DSC} & \textbf{NSD}
		& \textbf{DSC} & \textbf{NSD} & \textbf{DSC} & \textbf{NSD} \\
		\midrule
		\multicolumn{13}{l}{\textit{Unimodal approaches}} \\
		UNet & 49.33 & 52.13 & 64.49 & 69.12 & 79.43 & 81.93 & 40.66 & 44.16 & 71.41 & 77.18 & 60.40 & 62.07 \\
		UNet++ & 53.80 & 57.58 & 62.23 & 66.11 & 82.83 & 85.54 & 46.27 & 49.28 & 69.22 & 74.99 & 67.96 & 69.00 \\
		DeepLabv3 & 42.45 & 45.64 & 61.96 & 66.47 & 84.62 & 87.72 & 45.14 & 48.32 & 68.51 & 74.38 & 65.22 & 66.50 \\
		AttnUNet & 54.66 & 58.17 & 58.68 & 62.77 & 85.16 & 88.08 & 42.46 & 45.68 & 70.86 & 76.37 & 64.85 & 66.44 \\
		nnUNet & 56.32 & 60.78 & \bestscore{81.44} & \bestscore{86.38} & 88.67 & \bestscore{91.61} & 74.15 & 78.48 & 70.20 & 75.81 & 69.94 & 71.14 \\
		Swin-UNet & 39.87 & 45.20 & 41.26 & 45.83 & 81.04 & 84.12 & 36.84 & 43.05 & 62.10 & 70.43 & 57.14 & 58.81 \\
		TransUNet & 39.61 & 43.19 & 55.04 & 58.65 & 84.43 & 87.30 & 47.48 & 51.56 & 54.50 & 61.29 & 35.09 & 36.29 \\
		\midrule
		\multicolumn{13}{l}{\textit{Generic text-driven approaches}} \\
		LViT & 63.37 & 65.97 & 52.48 & 54.80 & 74.53 & 75.48 & 51.60 & 53.10 & 76.52 & 82.23 & 80.57 & 81.21 \\
		Ariadne's Thread & 35.51 & 36.39 & 58.70 & 60.01 & 66.28 & 67.25 & 74.98 & 76.40 & 59.86 & 63.13 & 76.12 & 76.68 \\
		\midrule
		\multicolumn{13}{l}{\textit{CLIP-based approaches}} \\
		CLIPSeg & 65.65 & 68.40 & 72.97 & 76.42 & 85.18 & 86.26 & 67.81 & 70.53 & 74.47 & 82.16 & 81.90 & 82.75 \\
		DenseCLIP & 55.09 & 57.41 & 60.56 & 61.87 & 88.54 & 89.56 & 73.73 & 75.80 & 66.95 & 73.86 & 62.18 & 63.48 \\
		ZegCLIP & 46.20 & 48.13 & 70.74 & 73.46 & 79.16 & 80.07 & 68.37 & 70.29 & 69.19 & 75.88 & 33.84 & 34.49 \\
		SAN & 66.99 & 69.56 & 77.92 & 81.76 & 89.20 & 90.21 & 66.79 & 69.36 & 72.36 & 78.78 & 71.51 & 72.17 \\
		MaPLe & 55.70 & 57.98 & 70.14 & 71.57 & 86.50 & 87.50 & 59.82 & 62.05 & 67.11 & 74.24 & 58.37 & 59.16 \\
		MaPLe + Decoder & 60.50 & 63.49 & 73.18 & 76.83 & 84.47 & 85.57 & 66.67 & 69.28 & 76.95 & 84.27 & 87.11 & 87.97 \\
		VLSM-Adapter & 63.85 & 66.60 & 73.19 & 76.81 & 86.81 & 87.95 & 71.74 & 74.44 & 74.90 & 82.06 & 76.31 & 77.14 \\
		CausalCLIPSeg & 51.29 & 53.02 & 73.97 & 77.27 & 84.89 & 85.86 & 60.35 & 62.24 & 70.58 & 77.18 & 82.61 & 84.17 \\
		CAT-Seg & \secondscore{68.01} & \secondscore{70.66} & 77.15 & 80.38 & 87.95 & 89.01 & 75.43 & 77.60 & 76.19 & 82.71 & 87.82 & 88.65 \\
		MedCLIPSeg & \bestscore{68.66} & \bestscore{71.35} & 79.07 & 82.71 & \bestscore{90.35} & \secondscore{91.40} & \secondscore{77.21} & \secondscore{79.53} & \secondscore{79.73} & \secondscore{86.27} & \secondscore{91.59} & \secondscore{92.38} \\
		\midrule
		\textbf{TNI-Seg (Ours)} & 67.43 & 70.08 & \secondscore{81.26} & \secondscore{84.94} & \secondscore{90.29} & 91.38 & \bestscore{80.69} & \bestscore{83.03} & \bestscore{80.46} & \bestscore{86.87} & \bestscore{92.12} & \bestscore{92.94} \\
		\bottomrule
	\end{tabular}
	\caption{Per-dataset clean-prompt DSC/NSD (\%) with 10\% labeled data;
	best/second-best results are bold/underlined.}
	\label{app:tab:clean_10}
\end{table*}

\begin{table*}[!tp]
	\centering
	\small
	\setlength{\tabcolsep}{2.5pt}
	\begin{tabular}{@{}lrrrrrrrrrrrr@{}}
		\toprule
		& \multicolumn{2}{c}{\textbf{BUSI}}
		& \multicolumn{2}{c}{\textbf{BTMRI}}
		& \multicolumn{2}{c}{\textbf{ISIC}}
		& \multicolumn{2}{c}{\textbf{Kvasir-SEG}}
		& \multicolumn{2}{c}{\textbf{QaTa-COV19}}
		& \multicolumn{2}{c}{\textbf{EUS}} \\
		\cmidrule(lr){2-3}\cmidrule(lr){4-5}\cmidrule(lr){6-7}
		\cmidrule(lr){8-9}\cmidrule(lr){10-11}\cmidrule(lr){12-13}
		\textbf{Method} & \textbf{DSC} & \textbf{NSD} & \textbf{DSC} & \textbf{NSD}
		& \textbf{DSC} & \textbf{NSD} & \textbf{DSC} & \textbf{NSD}
		& \textbf{DSC} & \textbf{NSD} & \textbf{DSC} & \textbf{NSD} \\
		\midrule
		\multicolumn{13}{l}{\textit{Unimodal approaches}} \\
		UNet & 56.28 & 59.90 & 70.40 & 74.98 & 82.44 & 85.68 & 41.88 & 44.93 & 68.23 & 73.05 & 57.23 & 58.45 \\
		UNet++ & 56.68 & 60.36 & 76.46 & 81.07 & 84.35 & 87.05 & 62.23 & 65.56 & 43.36 & 48.05 & 72.07 & 73.15 \\
		DeepLabv3 & 55.03 & 58.85 & 73.16 & 78.77 & 87.01 & 90.08 & 54.34 & 58.04 & 66.98 & 72.75 & 55.79 & 56.10 \\
		AttnUNet & 62.55 & 66.75 & 64.24 & 68.11 & 85.72 & 88.59 & 55.17 & 58.94 & 55.00 & 60.14 & 67.16 & 68.65 \\
		nnUNet & 62.28 & 66.29 & 83.20 & \bestscore{89.12} & 89.85 & \secondscore{92.76} & 80.96 & 84.91 & 72.84 & 78.41 & 71.26 & 72.44 \\
		Swin-UNet & 37.56 & 42.24 & 66.20 & 71.85 & 80.35 & 83.33 & 42.49 & 47.95 & 53.94 & 60.36 & 47.59 & 49.71 \\
		TransUNet & 46.21 & 49.91 & 58.33 & 62.24 & 86.04 & 88.82 & 51.51 & 55.95 & 50.09 & 56.19 & 39.33 & 40.57 \\
		\midrule
		\multicolumn{13}{l}{\textit{Generic text-driven approaches}} \\
		LViT & 62.31 & 64.64 & 76.21 & 79.53 & 81.02 & 81.97 & 72.52 & 74.43 & 78.99 & 84.55 & 82.94 & 83.60 \\
		Ariadne's Thread & 39.01 & 40.04 & 58.70 & 60.01 & 68.53 & 69.45 & 75.71 & 76.11 & 60.06 & 64.29 & 76.54 & 77.14 \\
		\midrule
		\multicolumn{13}{l}{\textit{CLIP-based approaches}} \\
		CLIPSeg & 70.35 & 73.18 & 74.91 & 78.40 & 86.45 & 87.59 & 73.67 & 76.41 & 78.77 & 85.74 & 85.72 & 86.72 \\
		DenseCLIP & 58.27 & 59.94 & 64.97 & 67.32 & 88.98 & 89.69 & 78.26 & 80.40 & 65.92 & 72.66 & 64.96 & 66.19 \\
		ZegCLIP & 49.86 & 51.88 & 73.18 & 76.11 & 79.39 & 80.24 & 71.95 & 73.75 & 72.99 & 80.09 & 87.37 & 88.00 \\
		SAN & 64.43 & 67.09 & 81.15 & 84.96 & 90.65 & 91.69 & 77.48 & 79.76 & 74.35 & 80.57 & 68.73 & 69.40 \\
		MaPLe & 63.94 & 66.42 & 72.87 & 73.91 & 87.89 & 88.89 & 71.68 & 73.85 & 67.43 & 74.68 & 65.39 & 65.93 \\
		MaPLe + Decoder & 67.12 & 69.75 & 79.78 & 83.74 & 87.89 & 88.98 & 74.96 & 77.57 & 79.52 & 86.15 & 88.58 & 89.39 \\
		VLSM-Adapter & 63.48 & 66.17 & 79.50 & 83.33 & 89.44 & 90.52 & 76.45 & 78.93 & 78.14 & 84.67 & 78.74 & 79.54 \\
		CausalCLIPSeg & 57.76 & 59.67 & 76.15 & 79.57 & 85.98 & 86.93 & 68.57 & 70.35 & 76.17 & 82.95 & 83.86 & 84.54 \\
		CAT-Seg & 73.08 & 75.76 & 80.07 & 83.59 & 89.61 & 90.67 & 80.11 & 82.50 & 79.12 & 85.45 & 84.73 & 85.54 \\
		MedCLIPSeg & \bestscore{77.73} & \bestscore{80.29} & \secondscore{83.93} & 87.69 & \secondscore{91.00} & 92.04 & \secondscore{84.21} & \secondscore{86.46} & \secondscore{81.83} & \secondscore{88.01} & \secondscore{91.79} & \secondscore{92.61} \\
		\midrule
		\textbf{TNI-Seg (Ours)} & \secondscore{77.46} & \secondscore{80.01} & \bestscore{85.09} & \secondscore{88.81} & \bestscore{92.07} & \bestscore{93.13} & \bestscore{86.59} & \bestscore{88.87} & \bestscore{83.41} & \bestscore{89.56} & \bestscore{92.74} & \bestscore{93.57} \\
		\bottomrule
	\end{tabular}
	\caption{Per-dataset clean-prompt DSC/NSD (\%) with 25\% labeled data;
	best/second-best results are bold/underlined.}
	\label{app:tab:clean_25}
\end{table*}

\begin{table*}[!tp]
	\centering
	\small
	\setlength{\tabcolsep}{2.5pt}
	\begin{tabular}{@{}lrrrrrrrrrrrr@{}}
		\toprule
		& \multicolumn{2}{c}{\textbf{BUSI}}
		& \multicolumn{2}{c}{\textbf{BTMRI}}
		& \multicolumn{2}{c}{\textbf{ISIC}}
		& \multicolumn{2}{c}{\textbf{Kvasir-SEG}}
		& \multicolumn{2}{c}{\textbf{QaTa-COV19}}
		& \multicolumn{2}{c}{\textbf{EUS}} \\
		\cmidrule(lr){2-3}\cmidrule(lr){4-5}\cmidrule(lr){6-7}
		\cmidrule(lr){8-9}\cmidrule(lr){10-11}\cmidrule(lr){12-13}
		\textbf{Method} & \textbf{DSC} & \textbf{NSD} & \textbf{DSC} & \textbf{NSD}
		& \textbf{DSC} & \textbf{NSD} & \textbf{DSC} & \textbf{NSD}
		& \textbf{DSC} & \textbf{NSD} & \textbf{DSC} & \textbf{NSD} \\
		\midrule
		\multicolumn{13}{l}{\textit{Unimodal approaches}} \\
		UNet & 60.46 & 64.38 & 81.47 & 86.06 & 86.85 & 89.93 & 72.12 & 75.51 & 66.36 & 71.15 & 62.38 & 63.80 \\
		UNet++ & 63.63 & 67.16 & 80.21 & 84.61 & 88.29 & 91.23 & 74.53 & 77.72 & 63.80 & 67.71 & 68.42 & 69.43 \\
		DeepLabv3 & 55.83 & 60.21 & 77.82 & 83.56 & 86.14 & 89.06 & 67.72 & 71.90 & 64.86 & 70.29 & 59.12 & 60.39 \\
		AttnUNet & 59.81 & 63.46 & 72.96 & 77.24 & 87.28 & 90.48 & 74.79 & 78.66 & 64.71 & 69.95 & 68.52 & 69.99 \\
		nnUNet & 68.15 & 71.97 & 85.30 & \secondscore{91.18} & 90.38 & \secondscore{93.21} & 83.45 & 87.30 & 74.44 & 79.89 & 71.42 & 72.50 \\
		Swin-UNet & 41.86 & 48.11 & 57.76 & 64.96 & 85.52 & 89.14 & 50.04 & 55.25 & 53.67 & 61.58 & 46.51 & 48.44 \\
		TransUNet & 41.95 & 45.95 & 62.60 & 67.63 & 86.43 & 89.27 & 54.78 & 59.41 & 52.98 & 58.79 & 32.58 & 34.73 \\
		\midrule
		\multicolumn{13}{l}{\textit{Generic text-driven approaches}} \\
		LViT & 62.74 & 65.29 & 78.89 & 82.17 & 89.18 & 90.20 & 78.63 & 80.54 & 80.21 & 85.51 & 83.63 & 84.36 \\
		Ariadne's Thread & 48.30 & 49.35 & 61.76 & 63.19 & 68.45 & 69.37 & 76.24 & 77.66 & 63.00 & 65.31 & 76.12 & 76.66 \\
		\midrule
		\multicolumn{13}{l}{\textit{CLIP-based approaches}} \\
		CLIPSeg & 71.37 & 74.15 & 75.63 & 79.09 & 88.47 & 89.57 & 76.03 & 78.58 & 80.17 & 87.05 & 86.12 & 87.02 \\
		DenseCLIP & 64.62 & 65.78 & 68.83 & 70.21 & 89.17 & 90.18 & 80.16 & 82.29 & 63.93 & 70.74 & 65.81 & 67.52 \\
		ZegCLIP & 63.76 & 65.79 & 73.54 & 76.35 & 80.58 & 81.47 & 74.98 & 76.83 & 74.90 & 82.17 & 89.47 & 90.21 \\
		SAN & 71.53 & 74.16 & 82.08 & 85.87 & 91.06 & 92.09 & 80.03 & 82.25 & 75.74 & 81.92 & 72.36 & 72.84 \\
		MaPLe & 65.58 & 68.06 & 74.13 & 75.66 & 88.51 & 89.51 & 76.56 & 78.71 & 70.15 & 77.35 & 72.68 & 73.42 \\
		MaPLe + Decoder & 73.70 & 76.59 & 81.87 & 85.49 & 89.79 & 90.89 & 79.95 & 82.43 & 80.57 & 87.15 & 90.39 & 91.30 \\
		VLSM-Adapter & 69.61 & 72.51 & 82.47 & 86.46 & 91.35 & 92.42 & 82.98 & 85.59 & 79.33 & 85.50 & 79.22 & 80.13 \\
		CausalCLIPSeg & 68.48 & 70.82 & 75.69 & 79.08 & 88.11 & 89.08 & 73.26 & 75.20 & 76.76 & 83.07 & 85.00 & 85.95 \\
		CAT-Seg & 72.95 & 75.54 & 83.48 & 85.14 & 90.43 & 91.48 & 83.85 & 85.17 & 80.87 & 87.17 & 88.32 & 89.17 \\
		MedCLIPSeg & \secondscore{81.48} & \secondscore{84.06} & \secondscore{85.93} & 89.75 & \secondscore{91.97} & 93.03 & \secondscore{88.18} & \secondscore{90.36} & \secondscore{82.97} & \secondscore{89.13} & \secondscore{92.57} & \secondscore{93.36} \\
		\midrule
		\textbf{TNI-Seg (Ours)} & \bestscore{81.85} & \bestscore{84.46} & \bestscore{87.97} & \bestscore{91.79} & \bestscore{92.92} & \bestscore{93.99} & \bestscore{89.42} & \bestscore{91.71} & \bestscore{84.61} & \bestscore{90.52} & \bestscore{92.87} & \bestscore{93.68} \\
		\bottomrule
	\end{tabular}
	\caption{Per-dataset clean-prompt DSC/NSD (\%) with 50\% labeled data;
	best/second-best results are bold/underlined.}
	\label{app:tab:clean_50}
\end{table*}

\begin{table*}[!tp]
	\centering
	\small
	\setlength{\tabcolsep}{2.5pt}
	\begin{tabular}{@{}lrrrrrrrrrrrr@{}}
		\toprule
		& \multicolumn{2}{c}{\textbf{BUSI}}
		& \multicolumn{2}{c}{\textbf{BTMRI}}
		& \multicolumn{2}{c}{\textbf{ISIC}}
		& \multicolumn{2}{c}{\textbf{Kvasir-SEG}}
		& \multicolumn{2}{c}{\textbf{QaTa-COV19}}
		& \multicolumn{2}{c}{\textbf{EUS}} \\
		\cmidrule(lr){2-3}\cmidrule(lr){4-5}\cmidrule(lr){6-7}
		\cmidrule(lr){8-9}\cmidrule(lr){10-11}\cmidrule(lr){12-13}
		\textbf{Method} & \textbf{DSC} & \textbf{NSD} & \textbf{DSC} & \textbf{NSD}
		& \textbf{DSC} & \textbf{NSD} & \textbf{DSC} & \textbf{NSD}
		& \textbf{DSC} & \textbf{NSD} & \textbf{DSC} & \textbf{NSD} \\
		\midrule
		\multicolumn{13}{l}{\textit{Unimodal approaches}} \\
		UNet & 70.04 & 73.88 & 86.06 & 90.71 & 89.10 & 92.06 & 80.26 & 83.53 & 76.97 & 82.32 & 68.53 & 69.92 \\
		UNet++ & 67.54 & 71.15 & 83.30 & 87.94 & 89.36 & 92.17 & 84.81 & 88.07 & 73.52 & 78.23 & 72.08 & 73.15 \\
		DeepLabv3 & 63.02 & 67.18 & 83.49 & 89.31 & 76.34 & 80.24 & 82.00 & 85.73 & 69.63 & 75.67 & 65.21 & 66.37 \\
		AttnUNet & 62.65 & 66.21 & 85.24 & 89.76 & 89.00 & 92.03 & 78.59 & 81.79 & 73.57 & 78.71 & 68.76 & 70.13 \\
		nnUNet & 76.85 & 80.70 & 86.91 & \secondscore{92.00} & 90.52 & 93.37 & 85.44 & 89.29 & 75.43 & 81.00 & 73.27 & 74.09 \\
		Swin-UNet & 50.37 & 56.13 & 65.34 & 72.51 & 88.10 & 91.00 & 58.69 & 63.87 & 69.69 & 72.43 & 57.96 & 59.95 \\
		TransUNet & 57.98 & 62.50 & 70.90 & 76.46 & 88.10 & 91.00 & 58.69 & 63.87 & 68.74 & 71.99 & 58.88 & 61.10 \\
		\midrule
		\multicolumn{13}{l}{\textit{Generic text-driven approaches}} \\
		LViT & 75.32 & 77.99 & 81.41 & 84.80 & 91.21 & 92.22 & 85.29 & 87.30 & 82.31 & 87.80 & 84.53 & 85.23 \\
		Ariadne's Thread & 57.26 & 58.22 & 69.96 & 71.40 & 68.37 & 69.30 & 77.42 & 78.79 & 70.70 & 73.94 & 76.71 & 77.31 \\
		\midrule
		\multicolumn{13}{l}{\textit{CLIP-based approaches}} \\
		CLIPSeg & 80.95 & 83.87 & 85.33 & 89.45 & 90.55 & 91.62 & 81.98 & 84.61 & 81.76 & 87.30 & 88.66 & 89.58 \\
		DenseCLIP & 71.85 & 74.39 & 70.30 & 72.34 & 89.29 & 90.32 & 79.32 & 81.37 & 65.84 & 72.72 & 68.52 & 70.17 \\
		ZegCLIP & 72.08 & 74.45 & 76.65 & 79.77 & 81.45 & 82.33 & 78.46 & 80.43 & 75.42 & 82.59 & 89.83 & 90.54 \\
		SAN & 77.99 & 80.75 & 85.27 & 89.14 & 91.39 & 92.41 & 83.16 & 85.23 & 76.81 & 82.88 & 75.07 & 75.67 \\
		MaPLe & 66.37 & 68.92 & 75.40 & 76.83 & 88.31 & 89.30 & 76.12 & 78.27 & 70.40 & 77.52 & 70.98 & 71.75 \\
		MaPLe + Decoder & 80.49 & 83.38 & 85.08 & 89.20 & 90.10 & 91.21 & 83.46 & 85.96 & 81.86 & 88.16 & 88.65 & 89.55 \\
		VLSM-Adapter & 80.90 & 83.71 & 85.03 & 89.01 & 91.30 & 92.38 & 85.89 & 88.34 & 81.15 & 87.10 & 78.82 & 79.76 \\
		CausalCLIPSeg & 76.11 & 78.70 & 81.71 & 85.30 & 89.47 & 90.46 & 78.77 & 80.79 & 75.67 & 82.37 & 86.30 & 87.59 \\
		CAT-Seg & 81.83 & 84.52 & 84.86 & 86.52 & 91.27 & 92.34 & 86.43 & 88.83 & 82.82 & 88.60 & 88.18 & 89.07 \\
		MedCLIPSeg & \bestscore{85.72} & \bestscore{88.35} & \secondscore{88.03} & 91.78 & \secondscore{92.54} & \secondscore{93.58} & \secondscore{90.15} & \secondscore{92.32} & \secondscore{83.41} & \secondscore{89.17} & \secondscore{92.11} & \secondscore{92.89} \\
		\midrule
		\textbf{TNI-Seg (Ours)} & \secondscore{84.70} & \secondscore{87.30} & \bestscore{88.79} & \bestscore{92.54} & \bestscore{93.32} & \bestscore{94.36} & \bestscore{92.20} & \bestscore{94.40} & \bestscore{85.25} & \bestscore{91.00} & \bestscore{92.95} & \bestscore{93.77} \\
		\bottomrule
	\end{tabular}
	\caption{Per-dataset clean-prompt DSC/NSD (\%) with 100\% labeled data;
	best/second-best results are bold/underlined.}
	\label{app:tab:clean_100}
\end{table*}

\FloatBarrier
\subsection{Dataset-Level OOD Robustness}

Table~\ref{app:tab:ood_dataset_results} reports the ten OOD targets
separately on a $[0,1]$ scale. The final row matches the six
corresponding TNI-Seg metrics in Table~\ref{tab:ood_text_intervention}.
BRISC and BKAI have the largest $|\Delta\mathrm{DSC}|$ values,
indicating that sensitivity to prompt interventions varies across targets.

\begin{table}[!htbp]
	\centering
	\small
	\renewcommand{\arraystretch}{.92}
	\captionsetup{skip=5pt}
	\setlength{\tabcolsep}{1.4pt}
	\begin{tabular}{@{}llrrrrrr@{}}
		\toprule
		\textbf{Source} & \textbf{Target} & \shortstack{Clean\\DSC} & \shortstack{Abs.\\$\Delta$DSC} & \textbf{MIE} & \textbf{P-Dice} & \textbf{FPA} & \shortstack{\textbf{Robust}\\\textbf{HM}} \\
		\midrule
		BUSI & BUSBRA & .6539 & .0648 & .0028 & .8176 & .0293 & .7899 \\
		BUSI & BUSUC & .8769 & .0517 & .0371 & .8873 & .0164 & .9179 \\
		BUSI & BUID & .8649 & .0589 & .0247 & .8729 & .0188 & .9168 \\
		BUSI & UDIAT & .7226 & .0713 & .0056 & .8314 & .0237 & .8370 \\
		Kvasir & ColonDB & .7244 & .0836 & .0069 & .8428 & .0226 & .8377 \\
		Kvasir & ClinicDB & .8442 & .0782 & .0213 & .8647 & .0191 & .9065 \\
		Kvasir & CVC300 & .8771 & .0625 & .0335 & .9011 & .0159 & .9196 \\
		Kvasir & BKAI & .7929 & .0954 & .0097 & .8259 & .0274 & .8807 \\
		BTMRI & BRISC & .8286 & .1427 & .0146 & .8392 & .0068 & .9002 \\
		ISIC & UWaterloo & .8276 & .0529 & .0118 & .8541 & .0310 & .9008 \\
		\midrule
		\multicolumn{2}{l}{\textbf{Macro average}}
		& \textbf{.8013}
		& \textbf{.0762}
		& \textbf{.0168}
		& \textbf{.8537}
		& \textbf{.0211}
		& \textbf{.8807} \\
		\bottomrule
	\end{tabular}
	\caption{Per-target OOD results under four text interventions.
		Each row first averages images and interventions; the final row
		macro-averages target datasets.}
	\label{app:tab:ood_dataset_results}
\end{table}

\subsection{Mask-Invariant Intervention Granularity}
\label{app:sec:invariant_details}

The core intervention table in the main paper averages BUSI, BTMRI,
ISIC, and Kvasir. For TNI-Seg, the signed DSC drops for diagnosis,
uncertainty, severity, and redundant-text edits are 0.0028, $-0.0001$,
$0.0000$, and 0.0071, respectively. The corresponding overall MIE is
0.0018 and pairwise mask Dice is 0.9895. Because signed DSC changes can
cancel, all experiment manifests also store $|\Delta\mathrm{DSC}|$ per
image; the four intervention-level averages are 0.0055, 0.0019, 0.0024,
and 0.0132, respectively.

\section{Model Complexity and Inference Efficiency}

The parameter and operation counts in Table~\ref{app:tab:complexity} use a single
image-prompt pair at $224\times224$. FLOPs are measured with fvcore, where one
fused multiply-add is counted as one operation. Elementwise activations,
sampling, indexing, and unsupported operators are omitted, so the values are
best interpreted as a consistent model-side estimate rather than end-to-end
latency.

\begin{table}[!htbp]
\centering
\small
\renewcommand{\arraystretch}{.92}
\captionsetup{skip=5pt}
\setlength{\tabcolsep}{3.2pt}
\begin{tabular}{lrr}
		\toprule
		\textbf{Parameter group} & \textbf{Total} & \textbf{Trainable} \\
		\midrule
		Frozen vision encoder & 86.193M & 0 \\
		Frozen text encoder & 109.711M & 0 \\
		Visual adapter & 2.109M & 2.109M \\
		TNI image-only anchor & 0.526M & 0.526M \\
		Clause type embedding & 0.006M & 0.006M \\
		Clause residual head & 0.525M & 0.525M \\
		Clause-relevance gate & 1.050M & 1.050M \\
		\midrule
		\textbf{Complete TNI-Seg} & \textbf{200.120M} & \textbf{4.216M} \\
		\bottomrule
	\end{tabular}
\caption{Parameter breakdown. TNI-specific modules add 2.107M trainable
	parameters.}
	\label{app:tab:complexity}
\end{table}

\begin{table}[!htbp]
\centering
\small
\renewcommand{\arraystretch}{.92}
\captionsetup{skip=5pt}
\setlength{\tabcolsep}{1mm}
\begin{tabular}{@{}lcccc@{}}
		\toprule
		\textbf{Model} & \textbf{Text?}
		& \shortstack{\textbf{Params.}\\\textbf{(M)}}
		& \shortstack{\textbf{FLOPs}\\\textbf{(G)}}
		& \shortstack{\textbf{Time}\\\textbf{(s)}} \\
		\midrule
		UNet & $\times$ & 14.8 & 50.3 & 0.55 \\
		UNet++ & $\times$ & 74.5 & 94.6 & 0.81 \\
		DeepLabv3 & $\times$ & 57.6 & 38.4 & 1.16 \\
		AttnUNet & $\times$ & 34.9 & 101.9 & 0.77 \\
		nnUNet & $\times$ & 19.1 & 412.7 & 1.55 \\
		Swin-UNet & $\times$ & 82.3 & 67.3 & 1.38 \\
		TransUNet & $\times$ & 105 & 56.7 & 1.22 \\
		LViT & $\checkmark$ & 29.7 & 54.1 & 1.74 \\
		Ariadne's Thread & $\checkmark$ & 44.0 & 49.8 & 2.39 \\
		CLIPSeg & $\checkmark$ & 1.1 & 66.8 & 1.35 \\
		DenseCLIP & $\checkmark$ & 89.7 & 66.7 & 1.50 \\
		ZegCLIP & $\checkmark$ & 10.6 & 67.6 & 1.68 \\
		SAN & $\checkmark$ & 8.2 & 90.0 & 1.46 \\
		MaPLe & $\checkmark$ & 7.1 & 66.9 & 1.45 \\
		MaPLe + Decoder & $\checkmark$ & 8.2 & 67.3 & 1.75 \\
		VLSM-Adapter & $\checkmark$ & 5.0 & 68.4 & 1.32 \\
		CausalCLIPSeg & $\checkmark$ & 57.2 & 158.3 & 4.39 \\
		CAT-Seg & $\checkmark$ & 34.8 & 69.7 & 2.34 \\
		MedCLIPSeg & $\checkmark$ & 18.7 & 73.6 & 1.51 \\
		\midrule
		\textbf{TNI-Seg (one sample)}
		& $\checkmark$ & \textbf{4.216} & \textbf{202.56} & \textbf{0.056} \\
		\textbf{TNI-Seg (30-sample avg.)}
		& $\checkmark$ & \textbf{4.216} & \textbf{6,076.75} & \textbf{1.662} \\
		\bottomrule
	\end{tabular}
\caption{
		Cross-model computational comparison. Baseline values are reproduced
		from Table~S2 of MedCLIPSeg \cite{koleilat2026medclipseg}. TNI-Seg is
		measured at $224\times224$; time reports synchronized mean forward
		latency.
	}
	\label{app:tab:efficiency_comparison}
\end{table}

A single stochastic forward requires 202.56 GFLOPs under the fvcore
convention, or 405.12 GFLOPs when multiplication and addition are counted
separately. Thirty test-time samples correspond to 6,076.75 or 12,153.50
GFLOPs under the two conventions, respectively. These figures exclude data
loading, file export, and metric computation.

Inference time is measured with batch size one, a fixed prompt, FP32
computation, and synchronized wall-clock timing over the model forward only.
The one-sample measurement uses 10 warm-up iterations followed by 50 timed
iterations, while the 30-sample measurement uses 3 warm-up iterations followed
by 10 timed iterations. The resulting mean latencies are
$0.0557\pm0.0020$\,s and $1.6619\pm0.0277$\,s, respectively.

For TNI-Seg, Params. denotes the 4.216M trainable parameters; its complete
frozen-plus-trainable parameter count remains 200.120M as reported in
Table~\ref{app:tab:complexity}.

\FloatBarrier
\section{Limitations and Scope}
\label{app:sec:scope}

First, clause labels are deterministic construction rules, not expert causal
annotations; gate-score AUROC therefore measures rule agreement rather than
clinical causality. Second, the parser targets controlled vocabulary, and
overlapping matches, dictionary-order truncation at eight clauses, or unseen
free-form expressions may alter its behavior. Third, the counterfactual and
image-inconsistent prompts are synthetic; full-template wrong-class,
wrong-organ, and hallucination prompts can change several attributes and are
composite robustness tests. Fourth, the original benchmark covers binary
segmentation and one released seed. Section~\ref{sec:extended-evaluation}
reports separate three-seed controls and a limited test of legitimate target
switching. Finally, pathway isolation does not remove parser-level coupling:
edits can change phrase matching, ordering, or truncation, motivating tests
with freer clinical language.
\end{document}